\documentclass[letterpaper]{article}
\usepackage{aaai2027}
\usepackage[hyphens]{url}
\usepackage{graphicx}
\usepackage{natbib}
\usepackage{caption}
\usepackage{amsmath,amssymb}
\usepackage{booktabs}
\usepackage{multirow}

\title{\rev{StructRecon: Robust Prior-Guided Neural Mapping under Trajectory-Constrained Degraded Geometry}}
\author{
    Xinhao~Liu\textsuperscript{\rm 1}, Yu~Wang\textsuperscript{\rm 1},
    Xiansheng~Guo\textsuperscript{\rm 1}\corresponding, Gordon~Owusu~Boateng\textsuperscript{\rm 2},\\
    Haonan~Si\textsuperscript{\rm 3}, Biao~Pan\textsuperscript{\rm 1},
    Lei~Huang\textsuperscript{\rm 1}, Nirwan~Ansari\textsuperscript{\rm 4}
}
\affiliations{
    \textsuperscript{\rm 1}School of Information and Communication Engineering, University of Electronic Science and Technology of China\\
    \textsuperscript{\rm 2}Department of Communications and Networking, Xi'an Jiaotong-Liverpool University, China\\
    \textsuperscript{\rm 3}Department of Electronic Engineering, Tsinghua University, China\\
    \textsuperscript{\rm 4}Advanced Networking Lab., Department of Electrical and Computer Engineering, New Jersey Institute of Technology, USA\\
    xsguo@uestc.edu.cn
}

\newcommand{\rev}[1]{#1}
\newcommand{\maintablestyle}{\small\setlength{\tabcolsep}{1mm}}
\shortcites{10943717}

\begin{document}

\maketitle
\begin{abstract}
    \rev{The same residual mismatch between a structural prior and live RGB-D can arise from a biased prior or a dynamic foreground, yet calls for either relaxing the prior or downweighting the observed depth. We present StructRecon, an online neural mapper centered on uncertainty-aware bidirectional arbitration (UBA), which uses depth ordering, rendering confidence, and world-space persistence to decide which source to downweight. Blocked dual-scale tri-planes and Prior-Guided Importance Sampling (PGIS) provide the scalable online backbone. On a single GTX1660 at $14.5$ FPS, StructRecon achieves $3.5$\,cm clean ATE on ICPARK-StructRecon-Benchmark and $9.8$\,cm under combined prior shift and high dynamic interference---versus $24.0$\,cm for a tuned fixed prior and $24.6$\,cm for residual-only weighting.}
\end{abstract}
% Replace these two placeholder URLs with the public release addresses.
\begin{links}
    \link{Code}{https://github.com/mihoutao-liu/StructRecon}
    \link{Dataset}{https://github.com/mihoutao-liu/StructRecon/tree/main/Datasets}
\end{links}

\section{Introduction}
\label{sec:intro}

Mobile robots are increasingly deployed beyond room-scale indoor scenes in \rev{large operational facilities}, where they repeatedly traverse long, layout-constrained spaces for \rev{navigation, inspection, asset management, and digital-twin maintenance}\rev{~\cite{cadena2016past,fragapane2021planning,halder2023robots,boje2020semantic}}. In such deployments, dense maps are not merely offline reconstruction outputs: they are \rev{mission-time perception assets} whose geometric correctness affects traversability, obstacle reasoning, and map maintenance. \rev{A facility robot can therefore neither rely solely on an offline prebuilt map nor postpone reconstruction until after the mission; it needs to maintain a current, navigation-usable 3D operational map during operation.}

\rev{Maintaining an operational map is difficult in trajectory-constrained facilities. Traversable-space layouts, traffic rules, and nonholonomic vehicle kinematics produce forward-dominant motion with limited lateral excitation and weak cross-track constraints. Long parking aisles---our target regime---combine weak texture and repeated structures with extended motion lacking sustained lateral excitation. The resulting lack of cross-track constraints leaves RGB-D observations locally informative but insufficiently constrained for long-range structural consistency. A complete operational route also contains local turns and transitions through elevator-lobby or service-corridor regions; we retain these naturally occurring transitions in deployment rather than cropping to straight-aisle segments.}

\rev{Facility robots also operate under unreliable connectivity, strict latency and safety requirements, and limited onboard power, thermal, and cost budgets, making workstation- or cloud-dependent reconstruction a poor fit for mission-time mapping at fleet scale~\cite{kehoe2015survey,ichnowski2023fogros2,chen2024fogros2ft}. Underground parking facilities concentrate these challenges and provide our representative stress-test setting.}

\rev{Beyond this persistent geometric under-constraint, the central algorithmic challenge is deciding which source to trust when maintaining the operational map. Structural priors supply long-range layout cues that are weakly constrained by forward-dominant observations, but they can be shifted, incomplete, or locally inconsistent with the actual static structure; live RGB-D provides current local evidence, but it can be corrupted by dynamic foregrounds, occlusions, or unreliable near-depth measurements.} We refer to these two failure modes as \rev{prior-side inconsistency} and \rev{observation-side inconsistency}, respectively. External structural priors can provide the global anchors missing from visual-only mapping~\cite{wijmans2017exploiting,s23052444,liu2026parkingtwin}, but rigid use of them can lock the map to incorrect geometry. Conversely, observation-only methods can adapt locally but lack sufficient long-range constraints under trajectory-constrained degraded geometry. Since both inconsistency types appear as residual mismatch yet require opposite responses, robust online mapping requires \rev{prior-data arbitration}: reducing prior influence under prior-side inconsistency and suppressing corrupted observations under observation-side inconsistency.

To address this problem, we propose \textbf{StructRecon}, whose central principle is \rev{\emph{bidirectional prior-data conflict routing}: the same residual mismatch is routed to suppress \emph{either} the prior \emph{or} the observation, rather than always down-weighting the larger residual as in robust weighting.} \rev{This routing rule, uncertainty-aware bidirectional arbitration (UBA), is the core of the method; blocked dual-scale tri-planes and Prior-Guided Importance Sampling (PGIS) are the enabling backbone that runs it online at scale under bounded edge-GPU memory.} \rev{Our contributions are fourfold:}
\begin{itemize}
    \item \rev{We formulate prior-guided online mapping as \emph{bidirectional prior-data conflict routing} and introduce UBA to decide which supervision source should yield when a structural prior and live RGB-D disagree. Depth ordering and rendering confidence provide instantaneous evidence, refined by lightweight world-space persistence without claiming causal identification.}
    \item \rev{Controlled residual-only, single-branch, and Soft-UBA variants show that both routing directions and the hard switch contribute under combined corruption. A no-persistence control shows that persistence reduces repeated misrouting of valid nearer geometry, while SR-Stale quantifies the remaining ambiguity.}
    \item We develop a scalable backbone combining blocked dual-scale tri-planes, active block scheduling, and PGIS for full-route online optimization within a $6$-GB GTX1660 deployment budget; the extent sweep shows that peak GPU memory during online optimization remains bounded by the active-block working set as mapped area grows by an order of magnitude.
    \item We provide comprehensive evaluation covering standardized cross-method comparison on an aisle-dominated benchmark, full-route deployment with naturally occurring transitions, frozen-parameter in-domain cross-facility transfer to two held-out sites, an indicative small-N closed-loop robot study, and edge deployment and visible non-prior overhead recovery analyses. The ICPARK-StructRecon dataset pairs structural priors with multimodal robot observations.
\end{itemize}

%-------------------------------------------------------------------------

\begin{figure*}[t]
    \centering
    \includegraphics[width=0.9\textwidth]{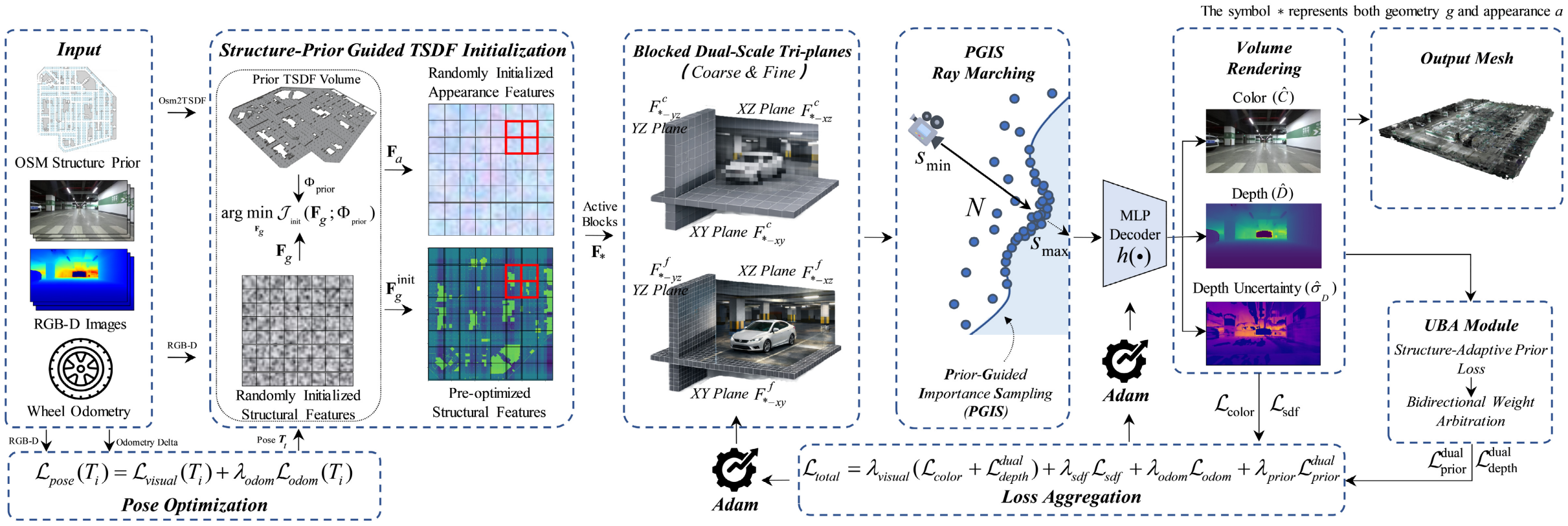}
    \caption{Overview of the StructRecon framework. Given an input RGB-D sequence and wheel-odometry measurements, a structural prior (CAD/OSM) provides a geometric backbone. The system adopts a block-wise dual-scale tri-plane representation and obtains initial geometric features via prior-guided warm-up initialization. During online optimization, PGIS refines the sampling strategy according to the prior geometry distribution; \rev{the UBA rule combines residual, rendering-confidence, and world-space persistence cues to downweight biased priors or truncate unreliable near-depth observations.}}
    \label{fig:system_overview}
\end{figure*}

\section{Related Work}

\noindent\textbf{\rev{Scalable neural and Gaussian mapping.}}
\rev{Neural implicit SLAM provides compact online dense maps, from early systems~\cite{Sucar_2021_ICCV,Zhu_2022_CVPR,Johari_2023_CVPR,wang2023coslam} to scalable or globally consistent variants~\cite{zhang2023goslam,deng2023plgslam,10611269,10943717}. Gaussian SLAM uses explicit primitives for efficient mapping and rendering~\cite{keetha2024splatam,Sandstrom_2025_CVPR,yan2024gsslam,xin2025lsgslam}, while hash grids, tensor factorizations, and block-wise neural fields motivate scalable parameterizations~\cite{muller2022instant,chen2022tensorf,tancik2022block}. These observation-driven methods still rely on texture, multi-view constraints, and parallax; scalability alone does not remove weak-parallax structural ambiguity.}

\noindent\textbf{\rev{Structural priors.}}
\rev{Structural priors from Manhattan/planar assumptions, layouts, CAD models, floorplans, or OSM data provide global anchors for reconstruction~\cite{furukawa2009manhattan,hedau2009layout,sun2019horizonnet,wijmans2017exploiting,s23052444,liu2026parkingtwin}. However, prior-guided systems often assume aligned, complete priors or enforce them with hard constraints or fixed weights. Real facility priors can be shifted, outdated, or incomplete, making rigid enforcement brittle; the key question is when a prior should anchor and when observations should override it.}

\noindent\textbf{\rev{Robust SLAM, uncertainty modeling, and positioning of UBA.}}

\rev{Robust SLAM handles unreliable observations through robust optimization, dynamic-object handling, and uncertainty modeling~\cite{schops2019badslam,scona2018staticfusion,bescos2018dynaslam,runz2018maskfusion,cartillier2024slaim,sandstrom2023uncleslam,wang2025uni}. Robust losses downweight large residuals. Uncertainty-aware methods model observation reliability. CG-SLAM estimates depth uncertainty in a 3D Gaussian field~\cite{hu2024cgslam}, and DG-SLAM combines motion masks with hybrid pose optimization for dynamic scenes~\cite{xu2024dgslam}. In prior-guided mapping, similar residuals can call for opposite responses. A shifted or stale prior calls for weaker prior supervision, while a dynamic near-depth foreground calls for weaker observation supervision. UBA uses depth ordering, rendering confidence, and world-space persistence to select which source to downweight. Its cues do not identify the cause of the conflict. ParkingTwin~\cite{liu2026parkingtwin} shares our domain and CAD/OSM prior but hard-anchors a planar ground. We compare UBA and its tri-plane/PGIS backbone with hard-prior, tuned fixed-prior, residual-only, single-branch, and Soft-UBA alternatives.}

\section{Method}
\label{sec:methods}

Given a calibrated RGB-D sequence $\{(I_{t}, D_{t})\}_{t=1}^{T}$ and incremental wheel-odometry poses $\Delta T_{t}^{odom}$, we jointly optimize camera poses and a continuous neural scene representation. Our StructRecon approach consists of three key components: (i) \textit{Structure-Prior Guided Truncated Signed Distance Function (TSDF) Initialization} together with \textit{Blocked Dual-Scale Tri-planes (coarse \& fine, with active blocks)}, (ii) \textit{PGIS Ray Marching} (prior-guided importance sampling), and (iii) \rev{the UBA module.} \rev{The blocked representation and PGIS provide the scalable optimization backbone, while UBA directionally routes conflicts between prior and RGB-D supervision.}

\subsection{Structure-Prior Guided TSDF Initialization and Blocked Dual-Scale Tri-planes}
\label{sec:prior_init}
To decouple scene scale from GPU memory, we partition the scene into XY grid blocks; each block stores coarse/fine dual-scale tri-plane features for geometry $\{F_g^c, F_g^f\}$ and appearance $\{F_a^c, F_a^f\}$.

\noindent\textbf{Active Block Scheduling \& Feature Decoding.}
We adopt a Least Recently Used (LRU) scheduling strategy based on the camera frustum, keeping only the blocks intersected by sampled rays (active blocks) on the GPU for gradient updates, while offloading inactive blocks to a CPU cache. \rev{This design is StructRecon's scalable backbone: peak GPU memory is bounded by the frustum-defined active-block working set, not total scene extent, keeping GPU use during online optimization within the edge budget as mapped area grows, while CPU-side storage scales with scene extent.} For a 3D point $p$, we project it onto the dual-scale tri-planes and bilinearly interpolate. The interpolated features are summed within each scale, concatenated across scales, and passed to a shallow MLP to decode the signed distance field (SDF) $\phi_g(p)$ and appearance features.

\noindent\textbf{Prior Extraction and 3D TSDF Generation.}
To accelerate convergence and provide a global anchor, we leverage nominal OSM topology vectorized from CAD blueprints~\cite{liu2026parkingtwin,feng2023osmag,cao2025osm2net} to construct a TSDF prior volume $\Phi_{prior}$ for geometric warm-up. Concretely, we first compute a 2D Euclidean distance field on the XY plane, and then extrude it along the Z axis under the Manhattan-world assumption to form a pseudo-3D boundary. Next, on a discrete voxel grid, we truncate and normalize the distance field to $[-1, 1]$, and fill solid interior regions (inside walls) with a constant negative value. This step transforms the discrete 2D topology into a continuous, differentiable zero level-set anchor.

Let $\tilde{\phi}_{prior}(p)$ denote the normalized prior field. On valid-mask points $m(p)=1$, the network initializes geometry by minimizing a weighted Huber loss $\mathcal{L}_{init}$.

\subsection{PGIS and Volume Rendering}
\label{sec:pgis}
\rev{PGIS is a task-oriented sampling strategy that uses the structural prior to reduce free-space sampling waste by concentrating samples near the prior zero level-set, while retaining uniform samples to allow observation-driven correction outside the prior support.}
For each pixel ray $r$, in addition to $N_s$ stratified uniform samples, we draw $N_p$ prior-guided samples. To focus computation near likely surfaces, the unnormalized sampling probability of point $p$ is defined from its truncated signed distance to the prior surface:
\begin{equation}
\tilde{\pi}(p) = m(p) \cdot \exp\left(-\frac{|\tilde{\phi}_{prior}(p)|}{\tau_{s}}\right),
\end{equation}
where $\tau_{s}$ is a temperature parameter controlling the sharpness of the distribution, and $m(p)$ is the mask indicating the valid prior boundary. Exploiting the exponential decay of a Laplace-like distribution, this formulation makes the sampling probability drop rapidly as points move away from the prior zero level-set. For positive total candidate weight $Z_r=\sum_{q\in\mathcal P_r}\tilde{\pi}(q)$, we sample using $\pi(p)=\tilde{\pi}(p)/Z_r$. An empty valid set or zero total weight assigns all $N_p$ slots to uniform sampling along the ray. Both cases use $N_s+N_p$ samples with $N_s:N_p=1:1$. After sorting by depth, the samples participate in volume rendering. The SDF is mapped to volume density via a smooth logistic approximation:
\begin{equation}
\sigma(p) = \beta \cdot \text{Sigmoid}(-\beta \phi_g(p)),
\end{equation}
where $\beta$ controls the surface sharpness. Accumulating samples yields the expected color $\hat{C}(r)$ and depth $\hat{D}(r)$, and we record the rendering weight $w_n$ at each sample (i.e., the product of transmittance and local opacity).

\subsection{\rev{UBA Module}}
\label{sec:dual_arbitration}
\rev{UBA is a lightweight online routing rule that decides which supervision term should yield when the structural prior and RGB-D disagree. Residual magnitude alone is insufficient: similar residuals can arise from a biased prior or a foreground-like observation yet require opposite responses. Consider two rays with rendered wall depth $\hat D(r)=4.0$\,m. On ray A, RGB-D measures the static wall at $D_{\mathrm{obs}}(r)=3.5$\,m, and the wall in the prior is shifted inward by $0.5$\,m. On ray B, RGB-D measures a pedestrian at $3.5$\,m in front of the wall. Residual magnitude ($0.5$\,m in both cases) cannot distinguish the two causes. Ray A calls for a lower prior weight and ray B for a lower depth weight.} \rev{The absolute depth residual is}
\begin{equation}
\rev{e_D(r) = |\hat{D}(r) - D_{\mathrm{obs}}(r)|,}
\end{equation}
\rev{and the unnormalized rendered-depth dispersion is}
\begin{equation}
\hat{\sigma}_D(r) = \sqrt{\sum_{n=1}^N w_n(z_n - \hat{D}(r))^2 + \epsilon}.
\end{equation}
\rev{This unnormalized depth-dispersion proxy uses weights that sum to the accumulated opacity. A conditional variance would normalize those weights. Low-opacity rays can therefore have small dispersion even at uncertain depths. UBA requires both low dispersion and a nearer observed surface. A single contradiction cannot distinguish transient interference from valid nearer static geometry inconsistent with a stale prior, so we refine it using repeated evidence in a lightweight world-space persistence score. With $\mathbf{x}_t=T_t\pi^{-1}(r_t,D_{\mathrm{obs}}(r_t))$, let $v(\mathbf{x}_t)$ denote its world-space cell. We then compute the indicator, cell-wise event, persistence score, and observation-suppression gate as}
\begin{equation}
\rev{
\begin{aligned}
c_{\mathrm{near}}(r_t)
&= \mathbb{I}\!\left[
D_{\mathrm{obs}}(r_t)<\hat{D}(r_t)-\tau_{\mathrm{occ}},
\ \hat{\sigma}_D(r_t)<\tau_{\mathrm{conf}}
\!\right],\\
\bar c_{\mathrm{near},t}(v)
&=\max_{r_t:\,v(\mathbf{x}_t)=v}c_{\mathrm{near}}(r_t),\\
p_t(v)
&= \rho p_{t-1}(v)+(1-\rho)\bar c_{\mathrm{near},t}(v),\\
c_{\mathrm{occ}}(r_t)
&= c_{\mathrm{near}}(r_t)\,
\mathbb{I}\!\left[p_t(v(\mathbf{x}_t))<\tau_{\mathrm{pers}}\right].
\end{aligned}
}
\end{equation}
\rev{The resulting data weight is}
\begin{equation}
\rev{
w_{\mathrm{data}}(r)=
\begin{cases}
\epsilon_{\mathrm{data}}, & c_{\mathrm{occ}}(r)=1,\\
1, & \text{otherwise},
\end{cases}
}
\end{equation}
\rev{and the prior weight is}
\begin{equation}
\rev{
w_{\mathrm{prior}}(r)=
\begin{cases}
1, & c_{\mathrm{occ}}(r)=1,\\
\exp(-\gamma_{\mathrm{prior}} \cdot e_D(r)), & \text{otherwise}.
\end{cases}
}
\end{equation}
\rev{The persistence score stabilizes routing rather than classifying cause or semantics. The responses are mutually exclusive: a non-persistent confident near-depth contradiction downweights depth supervision and preserves the prior; repeated near-depth evidence and other conflicts retain RGB-D supervision and relax the prior.}

\subsection{Joint Optimization Objective}
\label{sec:objective}
Our total loss combines the above UBA terms modulated by the UBA weights (the superscript \textit{dual} indicates terms directly reweighted by $w_{\mathrm{data}}$ or $w_{\mathrm{prior}}$):
\begin{equation}
    \begin{split}
    \mathcal{L}_{total} ={}& \lambda_{visual}(\mathcal{L}_{color} + \mathcal{L}_{depth}^{dual})
    + \lambda_{sdf}\mathcal{L}_{sdf} \\
    & + \lambda_{odom}\mathcal{L}_{odom}
    + \lambda_{\mathrm{prior}}\mathcal{L}_{prior}^{dual},
    \end{split}
\end{equation}
where $\mathcal{L}_{sdf}$ contains depth-guided in-band and free-space terms plus an Eikonal regularizer. \rev{$\mathcal{L}_{depth}^{dual}$ applies $w_{\mathrm{data}}(r)$ to rendered-depth supervision, whereas $\mathcal{L}_{prior}^{dual}$ applies $w_{\mathrm{prior}}(r)$ to prior-derived geometry. The depth-guided SDF terms inherit the same $w_{\mathrm{data}}$, so the suppressed depth also has less influence on the SDF. Color and Eikonal retain their original weights. Color gradients can still affect geometry and pose. Supplement Sections 4.2--4.4 give the loss normalizations, diagnostics, and coefficients.}

\begin{figure}[t]
    \centering
    \includegraphics[width=0.47\textwidth]{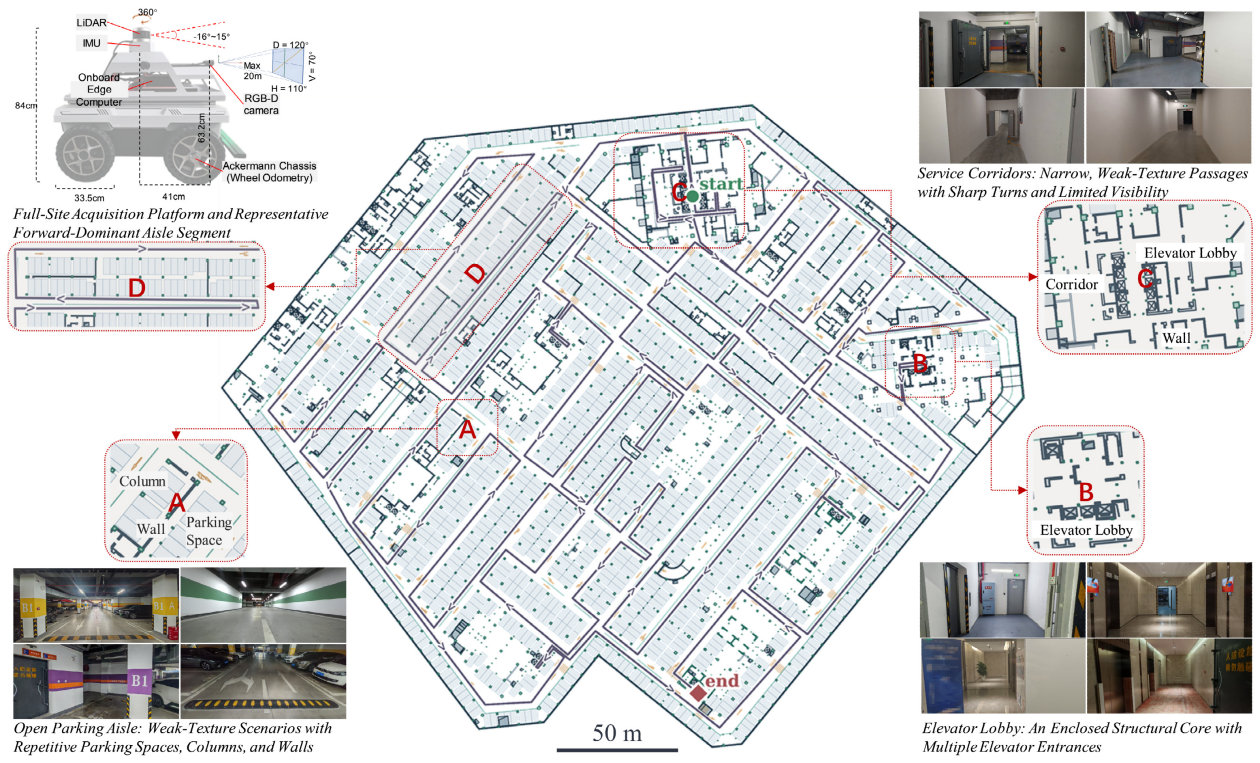}
    \caption{\rev{ICPARK-StructRecon-Full acquisition and coverage. The complete $2.70$-km route is approximately $90\%$ aisle-dominated and retains the natural transitions in callouts A--C. Standardized cross-method comparison uses the separate aisle-dominated benchmark. All data use the same Ackermann platform; panel D is a local magnification, whereas route statistics use all valid motion increments.}}
    \label{fig:icpark_full}
\end{figure}

\section{Experiments}
\label{sec:experiments}

\subsection{Experimental Setup}
\label{sec:exp_setup}

\paragraph{\rev{Evaluation protocol and deployment setting.}}
\rev{We organize the evaluation around four questions aligned with the target setting and UBA design: dense mapping under weak cross-track constraints, robustness to biased priors, suppression of dynamic foreground corruption, and robot-side deployment. ICPARK-StructRecon is collected in a real $68{,}000\,\mathrm{m}^2$ underground-parking facility with 1,397 parking spaces, structural priors, RGB/RGB-D, LiDAR, and pose streams. ICPARK-StructRecon-Benchmark provides a standardized $10{,}000\,\mathrm{m}^2$, $4{,}302$-frame aisle-dominated sequence for cross-method ranking and controlled conflict tests. ICPARK-StructRecon-Full retains the complete 137,724-frame, $2.70$-km route for deployment and scalability evaluation, while Site-A/B test frozen-parameter transfer within the same target regime. The full-route system uses ZED RGB-D, wheel odometry, and GTX1660-class compute and runs at $14.5$ FPS/$5.0$ GB; Supplement Section 3.6 reports the extent and transition results.}

\begin{figure}[t]
    \centering
    \includegraphics[width=1\linewidth]{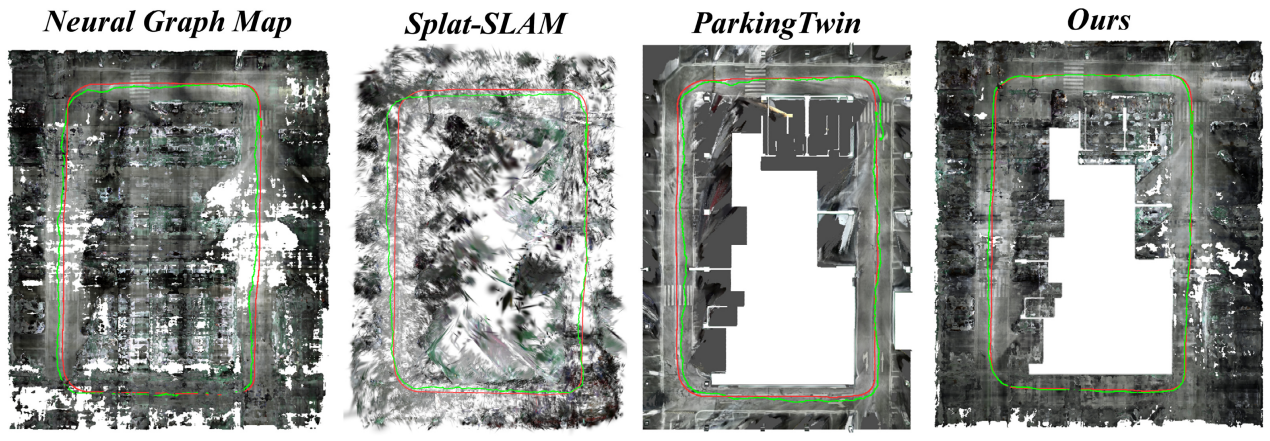}
    \caption{\rev{Global trajectory and mapping consistency on the benchmark sequence.}
    \rev{Green denotes reference and red estimated trajectories. The comparison shows drift in prior-free baselines, prior-induced ParkingTwin offset, and the closest alignment from StructRecon.}}
    \label{fig:traj_map}
\end{figure}
\begin{figure*}[t]
  \centering
  \includegraphics[width=0.70\linewidth]{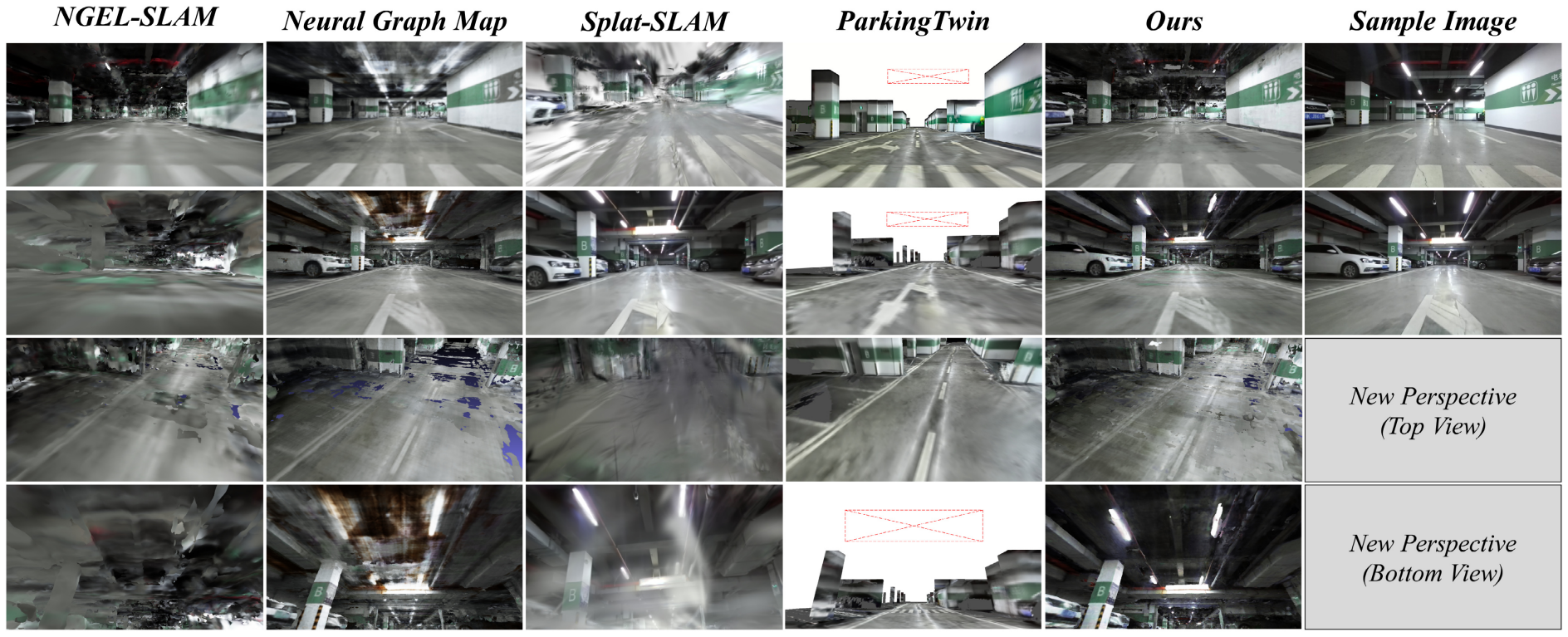}
  \caption{\rev{Qualitative reconstruction under degraded geometry.} \rev{Rows 1--2 show forward-view consistency, row 3 shows traversable ground, and row 4 shows RGB-D-visible overhead structures outside the 2D prior. Red crosses mark geometric holes.}}
  \label{fig:degenerate_geo}
\end{figure*}

\paragraph{\rev{Reference and evaluation.}}
\rev{Reference poses come from an independent high-precision LiDAR--IMU offline-SLAM and survey-reference pipeline, and reference geometry from an independently constructed LiDAR map/mesh. The CAD/OSM prior is independent of these references and is never corrected using evaluation ground truth. ATE applies one rigid SE(3) alignment per sequence, with neither segment-wise realignment nor Sim(3) scale correction. The same global transform is applied to reconstructed geometry, without method-specific ICP to the reference. We report Acc., Comp., C.D., and F-score@5cm using shared invalid-depth and moving-foreground masks. Human-annotated dynamic masks are used only for Real-Dyn grouping and evaluation masking; they are never available to any mapping method. All hyperparameters are selected on the development split and frozen for test, stress, and Site-A/B evaluation.}

\begin{table*}[t]
    \centering
    \small
    \setlength{\tabcolsep}{1mm}
    \begin{tabular*}{\textwidth}{@{\extracolsep{\fill}}llccccccccccc}
        \toprule
        Fam. & Method & P. & \multicolumn{5}{c}{Clean} & \multicolumn{2}{c}{Robust. ATE} & \multicolumn{3}{c}{Edge} \\
        \cmidrule(lr){4-8}\cmidrule(lr){9-10}\cmidrule(lr){11-13}
         &  &  & ATE$\downarrow$ & Acc.$\downarrow$ & Comp.$\downarrow$ & C.D.$\downarrow$ & F$\uparrow$ & S0.5$\downarrow$ & D-H$\downarrow$ & FPS$\uparrow$ & Mem.$^{\dagger}$ & GPU/6GB \\
        \midrule
        \multirow{3}{*}{Obs.} & NGEL-SLAM~\cite{10611269} & -- & 16.5 & 5.8 & 10.2 & 8.0 & 0.76 & N/A & 41.0 & N/A & 28 & 6kA/OOM \\
         & Neural Graph Map~(Bruns et~al.~\citeyear{10943717}) & -- & 17.8 & 5.6 & 9.7 & 7.7 & 0.78 & N/A & 39.5 & N/A & 18 & 6kA/OOM \\
         & GO-SLAM~\cite{zhang2023goslam} & -- & 22.1 & 5.7 & 9.9 & 7.8 & 0.77 & N/A & 45.3 & N/A & 24 & 6kA/OOM \\
        \midrule
        \multirow{2}{*}{Gauss.} & SplaTAM~\cite{keetha2024splatam} & -- & 32.0 & 5.8 & 10.5 & 8.2 & 0.75 & N/A & 46.0 & N/A & 48 & 4090/OOM \\
         & Splat-SLAM~\cite{Sandstrom_2025_CVPR} & -- & 48.0 & 6.9 & 12.8 & 9.9 & 0.68 & N/A & 68.0 & N/A & 16 & 4090/OOM \\
        \midrule
        \multirow{2}{*}{Unc.} & UncLe-SLAM~\cite{sandstrom2023uncleslam} & -- & 85.7 & 8.2 & 14.6 & 11.4 & 0.64 & N/A & 96.2 & N/A & 47 & 6kA/OOM \\
         & Uni-SLAM~\cite{wang2025uni} & -- & 35.0 & 6.8 & 12.0 & 9.4 & 0.70 & N/A & 48.8 & N/A & 25 & 6kA/OOM \\
        \midrule
        \multirow{2}{*}{Prior} & ParkingTwin~\cite{liu2026parkingtwin} & hard & 8.5 & 5.1 & 5.0 & 5.0 & 0.81 & 22.8 & 14.1 & 30.0 & 6 & 1660/Run \\
         & Fixed-best & fixed & 10.5 & 4.6 & 4.8 & 4.7 & 0.86 & 15.5 & 16.0 & 15.2 & 5 & 1660/Run \\
        \midrule
        \textbf{Ours} & \textbf{StructRecon} & \textbf{adapt.} & \textbf{3.5} & \textbf{3.5} & \textbf{4.1} & \textbf{3.8} & \textbf{0.92} & \textbf{7.4} & \textbf{5.6} & \textbf{14.5} & \textbf{5} & \textbf{1660/Run} \\
        \bottomrule
    \end{tabular*}
    \caption{\rev{Cross-method comparison on ICPARK-StructRecon-Benchmark. Errors are in cm, F-score is measured at 5\,cm, FPS in Hz, and peak GPU memory in GB. S0.5 shifts the prior by 0.5\,m and D-H denotes Real-Dyn High. Fixed-best uses the frozen development setting ($0.10\times$ nominal). $^{\dagger}$GPU/6GB identifies the native GPU (6kA: RTX6000 Ada, 4090: RTX4090, 1660: GTX1660) and whether the method runs or exceeds memory on the 6-GB GTX1660. Native-GPU memory permits only an order-of-magnitude comparison.}}
    \label{tab:degenerate_geometry}
\end{table*}
\paragraph{Trajectory-constrained degraded geometry.}
\rev{We characterize all valid motion increments of the complete ICPARK-StructRecon-Full trajectory rather than selected straight-aisle segments. The 137,724-frame, $2.70$-km route has a $4.3\%$ lateral-to-forward ratio and $93.2\%$ of frame-to-frame motions within $10^\circ$ of the local forward axis (Fig.~\ref{fig:icpark_full}). Approximately $90\%$ of frames are acquired along parking drive lanes and aisles, with the remainder in elevator-lobby, service-corridor, and connecting transitions retained under shared validity rules. These aggregate statistics characterize the dominant route-level acquisition regime---strongly forward-dominant---and do not imply identical degeneracy in every local region. The resulting lack of sustained cross-track excitation leaves RGB-D observations locally informative but insufficiently constrained for long-range structural consistency.}

\paragraph{Baselines.}
\rev{Tab.~\ref{tab:degenerate_geometry} compares baseline families that probe distinct failure modes. NGEL-SLAM, Neural Graph Map, and GO-SLAM test observation-driven neural mapping under weak parallax; SplaTAM and Splat-SLAM test explicit Gaussian mapping; UncLe-SLAM and Uni-SLAM test whether observation-side uncertainty alone is sufficient; ParkingTwin tests hard-prior anchoring; Fixed-best tests a development-tuned fixed prior weight that is then frozen; and controlled StructRecon variants isolate adaptive conflict routing. Prior-free rows quantify the drift that motivates using a prior in the target regime, while the hard- and fixed-prior rows isolate what adaptive arbitration adds once a prior is available. Prior-based methods use the same CAD/OSM prior. The comparison does not claim universal superiority of prior-guided mapping. Supplement Sections 2.2 and 2.4 give the configurations and failure criteria.}

% ------------------------------------------------------------------
\subsection{Reconstruction Performance under Degraded Geometry}
\label{sec:degenerate_eval}

\rev{All cross-method rankings use ICPARK-StructRecon-Benchmark; the complete route is reserved for deployment and scalability analysis.}

\subsubsection{Quantitative Mapping Performance}
\begin{figure}[t]
    \centering
    \includegraphics[width=1\linewidth]{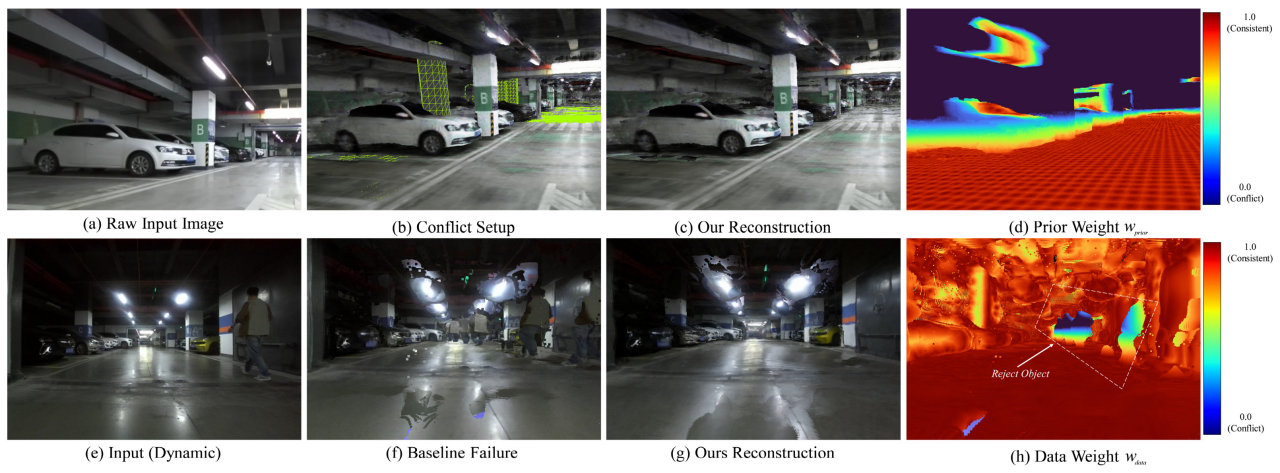}
    \caption{\rev{Successful UBA routing.} \rev{Top: prior suppression under a $0.5\,\text{m}$ shift; bottom: data truncation under dynamic foreground. Blue marks downweighted terms; Tab.~\ref{tab:ablation} further isolates world-space persistence and quantifies the remaining SR-Stale boundary.}}
    \label{fig:arbitration_vis}
\end{figure}

\rev{Tab.~\ref{tab:degenerate_geometry} shows that prior-free methods either exhibit substantial long-range drift or exceed the 6-GB deployment budget. A development-tuned fixed prior is already competitive (10.5\,cm ATE) but remains behind StructRecon on clean, shifted-prior, and high-dynamic conditions (3.5/7.4/5.6\,cm). Fig.~\ref{fig:traj_map} further contrasts prior-free drift, ParkingTwin's prior-induced offset, and StructRecon's closest global alignment. StructRecon operates within the target $6$-GB GTX1660 budget.}

\subsubsection{\rev{Navigation-plane consistency.}}

\rev{For the navigation plane (third row of Fig.~\ref{fig:degenerate_geo}), we examine the ground region that is critical for mobile-robot navigation. In Fig.~\ref{fig:degenerate_geo}, the prior-free baselines exhibit substantial geometric holes in the navigation plane, leading to broken traversability topology.} ParkingTwin produces a visually sharp ground surface by projecting image textures onto a predefined horizontal plane. While visually readable, this rigid plane discards genuine ground geometry such as slopes and speed bumps; StructRecon instead repairs topological holes while retaining observation-driven local refinement.

\noindent\textbf{\rev{Visible non-prior overhead recovery.}}
\rev{The fourth row of Fig.~\ref{fig:degenerate_geo} evaluates RGB-D-visible geometry outside the 2D prior support, not unobserved hallucination. The mask includes overhead reference points above the navigable ground, outside a prior buffer, with valid RGB-D observations. Under this protocol, ParkingTwin recovers negligible geometry (F-score@5cm 2.0\%), since ceilings and pipelines are absent from its planar prior, whereas StructRecon reaches 45.0\% F-score.}

% ---------------------------------------------------------------
% 4.3: Ablation and mechanism analysis
% ---------------------------------------------------------------

\subsection{\rev{Robustness to Prior Bias and Dynamic Interference}}
\label{sec:robustness}

\rev{We isolate prior-side and observation-side conflicts, their scene-level combination, and the remaining ambiguity of lightweight geometric routing. All method parameters remain frozen across conditions.}

\paragraph{\rev{Prior-shift sweep.}}
\rev{We translate only the CAD/OSM-derived prior in the map plane along the lateral direction, perpendicular to the forward-driving axis, while keeping RGB-D observations, odometry, reference poses, and reference geometry unchanged. The full sweep uses $0.25$, $0.5$, and $1.0$\,m translations and averages ATE RMSE over the two opposite lateral directions; Tab.~\ref{tab:degenerate_geometry} reports the $0.5$\,m point (S0.5), with the full sweep in Supplement Table 1. UBA obtains $7.4$\,cm ATE at S0.5 versus $15.5$\,cm for Fixed-best. The same ordering persists under a $3^\circ$ prior-yaw perturbation (8.0 versus 18.7\,cm); Supplement Table 17 gives all controls.}

\paragraph{\rev{Real-Dyn grouping.}}
\rev{For frame $t$, the dynamic pixel ratio is $r_t=N_{\mathrm{dyn}}^{(t)}/N_{\mathrm{valid}}^{(t)}$; segment means define Low ($<10\%$), Medium ($10$--$25\%$), and High ($>25\%$). Only actually moving foreground is annotated; parked vehicles are static. Dynamic masks are used for grouping and evaluation masking and are never available to any mapping method. D-H denotes the High group.}

\paragraph{\rev{Frozen-parameter in-domain cross-facility transfer.}}
\rev{Parameters selected on the development split are frozen on held-out Site-A/B without site-specific tuning.}

\begin{table}[t]
  \centering
  \small
  \setlength{\tabcolsep}{0.9mm}
  \begin{tabular*}{\columnwidth}{@{\extracolsep{\fill}}llcccc}
    \toprule
    Site & Method & Clean & S0.5 & D-H & S0.5$+$D-H \\
    \midrule
    \multirow{3}{*}{Site-A} & ParkingTwin & 9.8 & 24.6 & 14.2 & 31.8 \\
     & Fixed-best & 12.1 & 16.7 & 16.1 & 26.5 \\
     & \textbf{StructRecon} & \textbf{4.8} & \textbf{8.4} & \textbf{6.7} & \textbf{10.8} \\
    \midrule
    \multirow{3}{*}{Site-B} & ParkingTwin & 11.9 & 28.9 & 16.1 & 36.4 \\
     & Fixed-best & 14.7 & 19.7 & 18.3 & 31.1 \\
     & \textbf{StructRecon} & \textbf{5.7} & \textbf{9.8} & \textbf{7.6} & \textbf{12.7} \\
    \bottomrule
  \end{tabular*}
  \caption{\rev{Frozen-parameter in-domain cross-facility transfer (ATE RMSE, cm). S0.5 shifts the prior, D-H denotes high dynamics, and S0.5+D-H applies both in one sequence. Fixed-best uses the development-selected fixed-prior configuration from Tab.~\ref{tab:degenerate_geometry} ($0.10\times$ the nominal prior weight), while StructRecon uses its frozen development configuration. No site-specific tuning is performed. Entries are three-run means.}}
  \label{tab:cross_site_compact}
\end{table}

\rev{Tab.~\ref{tab:cross_site_compact} shows the same condition-dependent Fixed-best pattern across both layouts: relative to hard-prior ParkingTwin, it improves S0.5/combined but is less accurate on clean/D-H, consistent with the expected limitation of a globally fixed prior-data balance. StructRecon outperforms both baselines in all eight site-condition settings, including 10.8/12.7\,cm under combined stress versus 26.5/31.1\,cm for Fixed-best. This supports frozen cross-layout transfer within the aisle-dominated target regime, not ICPARK-StructRecon-Full transition regions or arbitrary facilities.}

\subsection{Ablation Study and Mechanism Analysis}
\label{sec:ablation}

\begin{table}[t]
  \centering
  \maintablestyle
  \setlength{\tabcolsep}{0.9mm}
  \begin{tabular*}{\columnwidth}{@{\extracolsep{\fill}}lccccc}
    \toprule
    Variant & Clean & S0.5 & D-H & Comb. & SR-Stale \\
    \midrule
    Fixed-best & 10.5 & 15.5 & 16.0 & 24.0 & 29.0 \\
    Residual-only & 9.6 & 18.2 & 14.8 & 24.6 & 12.4 \\
    Prior-only & 5.7 & 8.9 & 22.7 & 26.8 & \textbf{7.1} \\
    Data-only & 31.8 & 69.5 & 13.2 & 73.8 & 58.4 \\
    Soft UBA & 7.6 & 12.1 & 9.4 & 16.3 & 18.1 \\
    UBA w/o pers. & 4.5 & 10.2 & 6.3 & 12.0 & 22.8 \\
    \textbf{UBA} & \textbf{3.5} & \textbf{7.4} & \textbf{5.6} & \textbf{9.8} & 17.2 \\
    \bottomrule
  \end{tabular*}
  \caption{\rev{Controlled arbitration ATE RMSE (cm). Comb. applies S0.5 and D-H within one sequence. They may affect different rays. SR-Stale places a valid static surface $0.5$\,m nearer than its stale prior. UBA w/o persistence changes only that gate. Its full-condition row and all SR-Stale entries are standardized diagnostics; other Clean--Comb. values are three-run means except Data-only.}}
  \label{tab:ablation}
\end{table}

\rev{Branch-specific controls identify the role of bidirectional routing (Tab.~\ref{tab:ablation}). Under S0.5, Prior-only approaches UBA whereas Data-only fails, showing that biased priors require prior relaxation. Under D-H, the ordering reverses, as dynamic foreground instead requires depth downweighting. Neither single branch handles both failure modes, while under Combined, UBA substantially outperforms Residual-only, Soft UBA, and both single-branch controls. These results support bidirectional routing and show an additional benefit from hard switching under combined corruption.}

\rev{The two iteratively reweighted least squares (IRLS) baselines used the same inputs, backbone, and optimization budget as UBA. Cue-aware IRLS assigned continuous weights using the same depth ordering, dispersion, and persistence cues. Under Combined, mean ATE over three seeds was 18.4\,cm for Cauchy IRLS, 14.7\,cm for cue-aware IRLS, and 9.8\,cm for UBA. Their static-map F-scores at 5\,cm were 0.63, 0.68, and 0.79, respectively. When the clean-run $SE(3)$ alignment was held fixed for each method and seed, Combined ATE was 44.8\,cm for Fixed-best, 24.5\,cm for cue-aware IRLS, and 12.6\,cm for UBA.}

\rev{Conflict-ray routing confirms this specialization: 90.0\%/10.0\% of conflict rays route to prior/data suppression under S0.5, versus 15.1\%/84.9\% under D-H.}

\rev{\noindent\textbf{Persistence and remaining ambiguity.} Removing persistence raises Clean/S0.5/D-H/Combined ATE from 3.5/7.4/5.6/9.8 to 4.5/10.2/6.3/12.0\,cm---persistence stabilizes routing across all conditions, not only the SR-Stale diagnostic. On SR-Stale, it raises ATE from 17.2 to 22.8\,cm and data suppression from 73.9\% to 89.7\% (prior suppression: 26.1\% to 10.3\%). Persistence thus redirects repeated nearer-depth evidence toward prior relaxation. However, full UBA still trails Prior-only (7.1\,cm) and Residual-only (12.4\,cm) on SR-Stale, because a stale prior co-located with valid nearer geometry produces near-depth contradictions whenever the surface is visible. Intermittent visibility may delay the return to full depth weight. Conversely, foreground repeatedly observed in the same cell can accumulate enough evidence to relax a valid prior. These cases are difficult to distinguish from geometry and persistence alone.}

\rev{UBA's three-run standard deviation is at most 0.7\,cm on Clean/S0.5/D-H/Combined. Removing prior initialization and supervision within StructRecon raises ATE to 125.4\,cm; this internal ablation is not a competitive prior-free SLAM baseline. Replacing PGIS with uniform sampling raises ATE from 3.5 to 5.8\,cm and convergence time from 35 to 52 min. Supplement Tables 14 and 16 give repeated-run statistics and the 0.25--1.0\,m SR-Stale sweep.}

\subsection{\rev{Real-Robot Closed-Loop Task Evaluation}}
\label{sec:robot_task}

\begin{table}[t]
  \centering
  \maintablestyle
  \setlength{\tabcolsep}{0.6mm}
  \begin{tabular*}{\columnwidth}{@{\extracolsep{\fill}}lcccccccc}
    \toprule
    Method & Succ. & C-F & Intv. & Time & ATE$^{\dagger}$ & Gnd. & FPS & Mem. \\
    \midrule
    Wheel odom. & 8 & 8 & 5 & 69.7 & 23.8 & -- & -- & -- \\
    ParkingTwin & 13 & 13 & 2 & 56.0 & 11.7 & 7.9 & \textbf{30.0} & 5.9 \\
    Fixed-best & 14 & 14 & 2 & 52.0 & 11.0 & 6.0 & 15.2 & \textbf{5.0} \\
    \textbf{StructRecon} & \textbf{15} & \textbf{15} & \textbf{1} & \textbf{47.7} & \textbf{8.9} & \textbf{3.9} & 14.5 & \textbf{5.0} \\
    \bottomrule
  \end{tabular*}
  \caption{\rev{Real-robot trials ($n=16$ per method). Succ. counts goals reached in time, C-F trials without collision or emergency stop, and Intv. trials with manual takeover or reset. Time is the successful-trial mean (s), ATE/Gnd. are in cm, FPS in Hz, and memory in GB. Fixed-best and StructRecon use frozen development settings ($0.10\times$ nominal for Fixed-best, Table~\ref{tab:degenerate_geometry}). $^{\dagger}$ATE uses map-refined poses for these two methods and wheel odometry otherwise.}}
  \label{tab:robot_compact}
\end{table}

\rev{We evaluate whether StructRecon supports navigation-usable closed-loop behavior under a shared planning/control stack, not a new planner. All methods share the planner/controller and wheel-odometry prediction. Fixed-best and StructRecon also share the mapping backbone and RGB-D map-refinement localization; both use frozen development configurations without robot tuning. Tasks, controller, footprint, velocity/safety limits, platform, and evaluation protocol are fixed. Four start--goal tasks are repeated four times (16 trials/method), using a verified offline-LiDAR trajectory, shared ground ROI, and successful-trial mean time. Because localization differs across method families, cross-family results reflect system-level utility; Fixed-best versus StructRecon isolates fixed versus adaptive arbitration.}

\rev{Under the matched mapping/localization backbone, StructRecon improves over Fixed-best in success, time, ATE, and ground error (Tab.~\ref{tab:robot_compact}), suggesting that adaptive arbitration can benefit closed-loop operation. The small-$N$ study remains underpowered: Wilson intervals and Fisher tests (Supplement Table 5) distinguish only the comparison against wheel odometry, not ParkingTwin, Fixed-best, and StructRecon.}

\section{Conclusion}
\label{sec:conclusion}

We presented StructRecon for prior-guided online mapping under trajectory-constrained geometry. UBA decides which supervision source should yield under prior--observation conflict; world-space persistence reduces repeated misrouting but cannot resolve geometry-only same-ray ambiguity. Evaluation centers on forward-dominant parking facilities with usable 2D priors. Semantic cues may distinguish dynamic foreground from static surfaces behind stale priors.
\bibliography{main}

\end{document}

\maketitle

% ---------------------------------------------------------
% Supplementary Material
% ---------------------------------------------------------
\section{Supplementary Overview and Claim-to-Evidence Map}
\label{sec:supp_audit_map}

This supplement provides the protocols and extended evidence behind the main claims: ICPARK-StructRecon scale definitions, baseline and hardware status rules, full quantitative results, trajectory statistics, robustness protocols, visible non-prior overhead evaluation, mechanism-oriented ablations, real-robot closed-loop evaluation, implementation details, and operating boundaries.

% ---------------------------------------------------------
\section{Unified Evaluation Protocol}
\label{sec:supp_claim_robot}
\label{sec:supp_unified_protocol}

\subsection{ICPARK-StructRecon Scales and Evaluation Splits}
\label{sec:supp_icpark_scales}

ICPARK-StructRecon-Full is a $68{,}000\,\mathrm{m}^2$ underground-parking facility with $1{,}397$ parking spaces, structural priors, RGB/RGB-D, LiDAR, and pose streams. Its complete 137,724-frame, $2.70$-km trajectory is approximately $90\%$ aisle-dominated. The remaining elevator-lobby, service-corridor, and connecting transitions are retained under shared validity rules. Full-route aggregates therefore support deployment rather than balanced region-wise generalization.
ICPARK-StructRecon-Benchmark is the separate standardized $10{,}000\,\mathrm{m}^2$, $4{,}302$-frame target-regime sequence used for cross-method comparison with shared inputs, references, metrics, and hardware reporting. ICPARK-StructRecon-Full evaluates complete-route deployment and scalability, not cross-method ranking.

\subsection{Baseline Configuration}
\label{sec:supp_baseline_config}

Protocol: shared benchmark sequence and metrics; native input assumptions retained. Prior-free baselines use RGB-D or RGB input without structural priors, while ParkingTwin and StructRecon variants use the same CAD/OSM-derived prior with shared odometry. Edge feasibility is the primary deployment criterion and is evaluated on GTX1660 6GB: a method is marked OOM when it exceeds the 6GB edge budget before sequence completion. For OOM methods we additionally report a workstation-diagnostic peak memory measured on their native execution GPU (RTX6000 Ada or RTX4090), which we caution is not directly comparable across methods because it is collected on heterogeneous hardware; it is provided only to indicate the order of memory a method requires. Accuracy/robustness metrics (ATE, Acc., Comp., C.D., F-score) are computed on the same benchmark sequence regardless of execution GPU, so the geometric comparison remains hardware-independent; only the memory column and edge status reflect hardware.

\subsection{Trajectory and Reconstruction Metrics}
\label{sec:supp_metric_definitions}

\textbf{Trajectory accuracy.}
Reference camera poses are obtained independently using high-precision LiDAR--IMU offline SLAM constrained and verified against a survey reference. For benchmark ATE, each estimated trajectory is timestamp-associated to this reference and receives one rigid SE(3) alignment per sequence. We apply neither segment-wise realignment nor Sim(3) scale correction. Robot closed-loop ATE uses SE(2) alignment against its robot-side reference trajectory, as described separately below.

\textbf{Reconstruction accuracy and completeness.}
We compensate the LiDAR scans for motion using the offline reference poses, register the scans, and filter transient returns. We fuse the retained points into a TSDF with 4\,cm voxels and a 12\,cm truncation distance, then extract the reference mesh with Marching Cubes. The online mapper estimates its own poses from RGB-D and wheel odometry. The CAD/OSM structural prior is generated independently of the trajectory and geometry references and is never corrected using evaluation LiDAR ground truth. We apply the same global SE(3) transform used for trajectory evaluation to reconstructed geometry; no method receives a reconstruction-specific ICP alignment. Acc. is the mean reconstructed-to-reference nearest-neighbor distance, Comp. is the mean reference-to-reconstruction distance, and C.D. is $(\mathrm{Acc.}+\mathrm{Comp.})/2$. ATE, Acc., Comp., and C.D. are in cm. F-score is the harmonic mean of precision and recall at a 5\,cm distance threshold. All methods share the same invalid-depth mask. Human-annotated actually moving foreground is excluded from static-reconstruction evaluation; stationary parked vehicles are not labeled dynamic.

\textbf{Development and test separation.}
All loss weights, UBA thresholds, sampling settings, and fixed-prior weights are selected on the development split. They are frozen for the benchmark test sequence, every stress condition, and Site-A/B. The fixed-prior baseline uses $0.10\lambda_0$, where $\lambda_0$ denotes the nominal prior weight; it is never retuned per condition or site.

\textbf{Runtime and memory.}
We report throughput in frames per second (Hz) after warm-up, excluding offline data preparation, and peak GPU memory in GB. Peak GPU memory is the maximum observed mapping memory. Edge status is evaluated on GTX1660 6GB; workstation-GPU memory is reported for OOM@6GB methods.

\subsection{Hardware, Runtime, Memory, and Status}
\label{sec:supp_hardware_status}

Default edge hardware: GTX1660 6GB / i9-12900K / 32GB.
\noindent\textbf{Failure-status definitions.} \textbf{OOM}: GPU memory exceeded before sequence completion. \textbf{Diverged}: invalid tracking or mapping before completion. \textbf{Fail}: tracking loss, ATE RMSE $>$2m, or no valid metric output. \textbf{N/A}: perturbation or metric not applicable. \textbf{--}: unavailable archived metric. \textbf{Offline only}: cannot run under the target online RGB-D protocol. \textbf{Not supported}: implementation lacks the required input or output mode.

% ---------------------------------------------------------
\section{Task-Specific Protocols and Full Results}
\label{sec:supp_task_protocols}

\subsection{Full Quantitative Comparison}
\label{sec:supp_full_quant}

\begin{table*}[t]
\centering
\small
\setlength{\tabcolsep}{2.5pt}
\renewcommand{\arraystretch}{1.08}
\rev{
\begin{tabular*}{\textwidth}{@{\extracolsep{\fill}}l*{14}{c}}
\toprule
\textbf{Method} & \multicolumn{5}{c}{\textbf{Clean}} & \multicolumn{6}{c}{\textbf{Robustness}} & \multicolumn{2}{c}{\textbf{Edge}} & \textbf{} \\
\cmidrule(lr){2-6}\cmidrule(lr){7-12}\cmidrule(lr){13-14}
\textbf{} & \textbf{ATE} & \textbf{Acc.} & \textbf{Comp.} & \textbf{C.D.} & \textbf{F} & \textbf{S0.25} & \textbf{S0.5} & \textbf{S1.0} & \textbf{D-L} & \textbf{D-M} & \textbf{D-H} & \textbf{FPS} & \textbf{Mem.$^{\dagger}$} & \textbf{Status} \\
\midrule
\multicolumn{15}{l}{\emph{Observation-driven / prior-free methods}} \\
NGEL-SLAM & 16.5 & 5.8 & 10.2 & 8.0 & 0.76 & N/A & N/A & N/A & -- & -- & 41.0 & N/A & 28 & OOM \\
Neural Graph Map & 17.8 & 5.6 & 9.7 & 7.7 & 0.78 & N/A & N/A & N/A & -- & -- & 39.5 & N/A & 18 & OOM \\
GO-SLAM & 22.1 & 5.7 & 9.9 & 7.8 & 0.77 & N/A & N/A & N/A & -- & -- & 45.3 & N/A & 24 & OOM \\
SplaTAM & 32.0 & 5.8 & 10.5 & 8.2 & 0.75 & N/A & N/A & N/A & -- & -- & 46.0 & N/A & 48 & OOM \\
Splat-SLAM & 48.0 & 6.9 & 12.8 & 9.9 & 0.68 & N/A & N/A & N/A & -- & -- & 68.0 & N/A & 16 & OOM \\
UncLe-SLAM & 85.7 & 8.2 & 14.6 & 11.4 & 0.64 & N/A & N/A & N/A & -- & -- & 96.2 & N/A & 47 & OOM \\
Uni-SLAM & 35.0 & 6.8 & 12.0 & 9.4 & 0.70 & N/A & N/A & N/A & -- & -- & 48.8 & N/A & 25 & OOM \\
\midrule
\multicolumn{15}{l}{\emph{Hard-prior / fixed-prior methods}} \\
ParkingTwin & 8.5 & 5.1 & 5.0 & 5.0 & 0.81 & 12.4 & 22.8 & Fail & 9.8 & 11.9 & 14.1 & 30.0 & 6 & Runs \\
Fixed-best ($0.10\lambda_0$) & 10.5 & 4.6 & 4.8 & 4.7 & 0.86 & -- & 15.5 & -- & -- & -- & 16.0 & 15.2 & 5 & Runs \\
\midrule
\multicolumn{15}{l}{\emph{Full model}} \\
\textbf{StructRecon} & \textbf{3.5} & \textbf{3.5} & \textbf{4.1} & \textbf{3.8} & \textbf{0.92} & \textbf{5.0} & \textbf{7.4} & \textbf{11.5} & \textbf{4.1} & \textbf{4.8} & \textbf{5.6} & \textbf{14.5} & \textbf{5} & \textbf{Runs} \\
\bottomrule
\end{tabular*}}
\caption{\rev{Full quantitative comparison on ICPARK-StructRecon-Benchmark. Distances are in cm, F is F-score at 5\,cm, FPS is in Hz and memory in GB. Fixed-best uses the development-selected $0.10\lambda_0$ and is frozen across test conditions. N/A denotes not applicable, and -- denotes a diagnostic not run for that configuration. $^{\dagger}$Mem. is each method's peak GPU memory on its native execution GPU, not a same-hardware ranking.}}
\label{tab:supp_full_quantitative}
\end{table*}
\begin{table}[t]
\centering
\small
\setlength{\tabcolsep}{2.5pt}
\renewcommand{\arraystretch}{1.08}
\rev{
\begin{tabular*}{\columnwidth}{@{\extracolsep{\fill}}lcccccc}
\toprule
Scale & Frames & Path & Fwd. & Lat. & L/F & $<10^\circ$ \\
\midrule
Bench. & 4,302 & 149.7m & 149.1m & 9.4m & 6.3\% & 91.4\% \\
Full & 137,724 & 2.70km & 2692.9m & 116.6m & 4.3\% & 93.2\% \\
\bottomrule
\end{tabular*}}
\caption{\rev{Trajectory-constraint statistics computed from the complete ICPARK-StructRecon-Benchmark and ICPARK-StructRecon-Full trajectories.}}
\label{tab:supp_traj_stats}
\end{table}
\begin{table}[t]
\centering
\small
\setlength{\tabcolsep}{2.5pt}
\renewcommand{\arraystretch}{1.08}
\rev{
\begin{tabular*}{\columnwidth}{@{\extracolsep{\fill}}lccc}
\toprule
Method & P@5cm & R@5cm & F@5cm \\
\midrule
ParkingTwin & 1.3\% & 4.0\% & 2.0\% \\
\textbf{StructRecon} & \textbf{37.6\%} & \textbf{56.0\%} & \textbf{45.0\%} \\
\bottomrule
\end{tabular*}}
\caption{\rev{Visible non-prior overhead recovery.}}
\label{tab:supp_non_prior_overhead}
\end{table}
\begin{table}[t]
\centering
\small
\setlength{\tabcolsep}{3.0pt}
\renewcommand{\arraystretch}{1.08}
\begin{tabular*}{\columnwidth}{@{\extracolsep{\fill}}lrrr}
\toprule
Fixed weight & Clean & S0.5 & D-H \\
\midrule
$0.03\lambda_0$ & 18.0 & 24.0 & 20.5 \\
$\mathbf{0.10\lambda_0}$ & \textbf{10.5} & \textbf{15.5} & \textbf{16.0} \\
$0.30\lambda_0$ & 14.5 & 31.0 & 27.0 \\
$1.00\lambda_0$ & 42.1 & 78.9 & 55.9 \\
\bottomrule
\end{tabular*}
\caption{Fixed-prior sensitivity (ATE RMSE, cm). The $0.10\lambda_0$ setting is selected on development and used as Fixed-best; the former $1.00\lambda_0$ result is retained only as an overly strong coupling sensitivity point.}
\label{tab:supp_fixed_sweep}
\end{table}
\begin{table}[t]
\centering
\small
\setlength{\tabcolsep}{2.5pt}
\renewcommand{\arraystretch}{1.08}
\rev{
\begin{tabular*}{\columnwidth}{@{\extracolsep{\fill}}lccc}
\toprule
Method & Succ./C-F & Wilson 95\% & Fisher $p$ \\
\midrule
Wheel Odom. & 8/16 & [28, 72] & 0.015 \\
ParkingTwin & 13/16 & [57, 93] & 0.60 \\
Fixed-best & 14/16 & [64, 97] & 1.00 \\
\textbf{StructRecon} & \textbf{15/16} & \textbf{[72, 99]} & -- \\
\bottomrule
\end{tabular*}}
\caption{\rev{Succ. counts trials reaching the goal within the timeout, and C-F counts trials without a collision or emergency stop. The counts coincide for all four methods, so they share the reported Wilson 95\% interval. Fisher $p$ is the two-sided trial-level comparison against StructRecon. Only Wheel Odom. is nominally distinguishable; the prior-based comparisons are underpowered at $n{=}16$.}}
\label{tab:supp_robot_stats}
\end{table}
Prior-shift applies only to prior-based methods; Real-Dyn uses grouped dynamic-interference conditions shared across methods.

\subsection{Trajectory-Constraint Characterization}
\label{sec:supp_traj_constraint}

\paragraph{Motion decomposition.}
We decompose ground-plane frame-to-frame translations into forward and lateral components. ICPARK-StructRecon-Benchmark uses the trajectory's principal direction as its forward axis, whereas ICPARK-StructRecon-Full uses each pose's local forward axis. Full-site statistics aggregate all valid displacements of the complete $2.70$-km route, including facility transitions. They characterize the dominant route-level motion distribution, not identical degeneracy in every subregion. Forward and lateral motions are accumulated as absolute components before computing their ratio.

\paragraph{Heading-angle statistic.}
For each frame-to-frame displacement, the heading angle is measured against the corresponding forward axis on the ground plane. The within-$10^\circ$ statistic is the percentage of displacements whose angular deviation is below $10^\circ$.

\subsection{Prior-Shift and Real-Dyn Robustness}
\label{sec:supp_additional_eval}
\label{sec:supp_robustness_protocols}

\paragraph{Prior-shift protocol.}
Only the CAD/OSM-derived structural prior is translated in the map plane along the lateral direction. RGB-D stream, odometry input, reference geometry, and evaluation frame remain unchanged. Each magnitude uses equal left and right offsets; the table reports mean ATE RMSE. Prior-free methods are marked N/A.

\paragraph{Real-Dyn grouping protocol.}
For each frame $t$, human annotations identify actually moving foreground within the shared valid-depth ROI; stationary parked vehicles are not dynamic. We compute $r_t=N_{\mathrm{dyn}}^{(t)}/N_{\mathrm{valid}}^{(t)}$ and define the segment statistic $R_{\mathrm{dyn}}=T^{-1}\sum_{t=1}^{T}r_t$. Low, Medium, and High contain segments with $R_{\mathrm{dyn}}<10\%$, $10\%\leq R_{\mathrm{dyn}}\leq25\%$, and $R_{\mathrm{dyn}}>25\%$, respectively. The groups contain 3/3/4 non-overlapping segments and 1324/1468/1289 frames. Frames without sufficient annotation coverage or outside the shared ROI are excluded, leaving 4,081 frames. Dynamic masks are used only for this grouping and for necessary evaluation masking; they are never supplied to mapping, localization, sampling, losses, UBA, or pose refinement for any method.

\paragraph{Evaluation consistency and failure criteria.}
All robustness results are computed in the same evaluation frame as the Clean sequence. OOM follows the status definitions above; Fail denotes tracking loss or ATE RMSE $>$ 2m. \rev{Every prior-based robustness entry (ParkingTwin, Fixed-best, and StructRecon) reported in the main paper and in Tab.~\ref{tab:supp_full_quantitative} is computed from a per-condition raw record under a shared schema, avoiding manual transcription and preserving traceability to source measurements.}

\subsection{Visible Non-Prior Structure Evaluation}
\label{sec:supp_non_prior_overhead}

\textbf{Scope.} RGB-D-visible geometry absent from the 2D structural prior; unobserved structures excluded.

\paragraph{Mask construction.}
The mask is constructed from reference geometry. A reference point is included if it lies above the navigable ground, is horizontally outside a fixed buffer around the 2D structural prior, is supported by at least one valid RGB-D observation, and belongs to a region with valid reference overhead geometry. Unobserved regions are excluded.

\paragraph{Metric computation.}
Within the masked region, reconstructed surface points and reference overhead points are compared with a 5cm threshold. Precision@5cm is the fraction of reconstructed non-prior overhead points within 5cm of the masked reference geometry. Recall@5cm is the fraction of masked reference overhead points recovered within 5cm. F-score@5cm is computed from precision and recall.

\paragraph{Fusion at reference poses.}
As a diagnostic, we fused the RGB-D observations at reference camera poses in place of online pose estimates. F-score at 5\,cm was 0.95 across the whole map and 0.61 on the visible overhead mask defined above. These empirical scores apply to this fusion run and its evaluation masks.

\paragraph{Mask parameters.}
The non-prior overhead mask includes reference points above the navigable ground ($>$0.5m height threshold), horizontally outside a 0.3m buffer around the 2D structural prior footprint, supported by at least one valid RGB-D observation, and located in regions with valid reference overhead geometry. Unobserved regions are excluded. Precision/Recall/F-score are computed at a 5cm distance threshold.

\begin{table}[t]
\centering
\small
\setlength{\tabcolsep}{2.5pt}
\renewcommand{\arraystretch}{1.08}
\rev{
\begin{tabular*}{\columnwidth}{@{\extracolsep{\fill}}lcccccc}
\toprule
Method & Succ. & C-F & Intv. & Time & ATE$^{\dagger}$ & Ground \\
\midrule
Wheel Odom. & 8/16 & 8/16 & 5/16 & 69.7s & 23.8cm & -- \\
ParkingTwin & 13/16 & 13/16 & 2/16 & 56.0s & 11.7cm & 7.9cm \\
Fixed-best & 14/16 & 14/16 & 2/16 & 52.0s & 11.0cm & 6.0cm \\
\textbf{StructRecon} & \textbf{15/16} & \textbf{15/16} & \textbf{1/16} & \textbf{47.7s} & \textbf{8.9cm} & \textbf{3.9cm} \\
\bottomrule
\end{tabular*}}
\caption{\rev{Closed-loop robot benchmark metrics under the shared downstream stack. Intv. counts trials with manual takeover or reset. Fixed-best is frozen at $0.10\lambda_0$ without robot-side tuning. $^{\dagger}$ATE uses native localization: refined RGB-D-to-map pose for Fixed-best/StructRecon and wheel odometry for Wheel Odom./ParkingTwin. The cross-family comparison is system-level; Fixed-best versus StructRecon is matched in mapping and localization except for prior-data arbitration.}}
\label{tab:supp_robot_metrics}
\end{table}
\subsection{Real-Robot Closed-Loop Evaluation}
\label{sec:supp_robot_protocol}

\paragraph{Task setup.}
Robot benchmark: four fixed start-goal point-to-point tasks with four repeats each, i.e., 16 trials per method. The platform is an Ackermann mobile robot with ZED stereo at 15 Hz, wheel odometry, GTX1660 6GB / i9-12900K / 32GB onboard compute, and a fixed GlobalPlanner + teb\_local\_planner stack. The robot footprint, safety margin, velocity limits, task set, and timeout rules are fixed across methods.

With live RGB-D input at 15\,Hz, StructRecon processed 14.5 frames/s. The image drop rate, the fraction of incoming frames skipped by the mapper, was 3.3\% (about 33 per 1,000 input frames). Wheel-odometry increments continued to accumulate between retained images. The 35-minute convergence time measures the separate PGIS optimization run.

\paragraph{Mapping-to-navigation interface.}
The mapping backend is connected to the shared downstream costmap and localization interface. Wheel odometry predicts each pose. Fixed-best and StructRecon share structure-prior TSDF initialization, blocked dual-scale tri-planes, active-block scheduling, PGIS, RGB-D input, optimizer, optimization budget, map updates, and RGB-D-to-map pose refinement. Their only experimental difference is prior-data arbitration: Fixed-best uses the development-selected $0.10\lambda_0$ fixed prior, frozen without robot-side tuning, whereas StructRecon uses UBA. The wheel-odometry lower bound and ParkingTwin instead use odometric localization against their respective obstacle layers. The reconstructed surface (or ParkingTwin's static prior layer) is projected into the shared ground-plane costmap: valid near-ground estimates form traversable cells, surfaces above the ground band form obstacles, and invalid, unobserved, or overhead cells are excluded. The same planner, controller, footprint, safety margin, velocity limits, tasks, hardware, and timeout rules are used throughout.

\paragraph{Reference trajectory construction.}
Reference trajectory source: offline LiDAR mapping, SE(2) alignment, and manual verification. Success means reaching the goal within timeout; C-F means no collision or emergency stop; intervention means manual takeover or reset; Ground is traversable-ground height RMSE on the shared 0.08m-grid ROI. For robot ATE, the estimate is the backend-refined pose for Fixed-best and StructRecon or the wheel-odometry pose for the Wheel Odom. and ParkingTwin baselines; it is associated to the reference by timestamp before alignment.

\paragraph{Statistical scope.}
The closed-loop benchmark uses 4 fixed tasks $\times$ 4 repeats $=$ 16 trials per method. We report Succ./C-F/Intv. as integer counts out of 16 and continuous metrics (Time, ATE, Ground) as means over the relevant trials. Table~\ref{tab:supp_robot_metrics} reports these aggregate means.

\rev{Tab.~\ref{tab:supp_robot_stats} reports Wilson 95\% intervals and two-sided Fisher tests from the count totals. StructRecon versus Wheel Odom. is nominally distinguishable under the trial-level test ($15/16$ versus $8/16$, $p=0.015$), whereas ParkingTwin ($13/16$, $p=0.60$) and Fixed-best ($14/16$, $p=1.00$) are not distinguishable from StructRecon at this sample size. Because the trials comprise four repeats of four fixed tasks, within-task correlation may further reduce effective degrees of freedom. We therefore treat success-rate differences among the prior-based systems as indicative. The matched Fixed-best comparison is interpreted primarily through the reported navigation-plane ground error (6.0 versus 3.9\,cm) and the consistent direction of the other end-to-end outcomes, not as a powered success-rate claim.}

\begin{figure}[t]
\centering
\includegraphics[width=\linewidth]{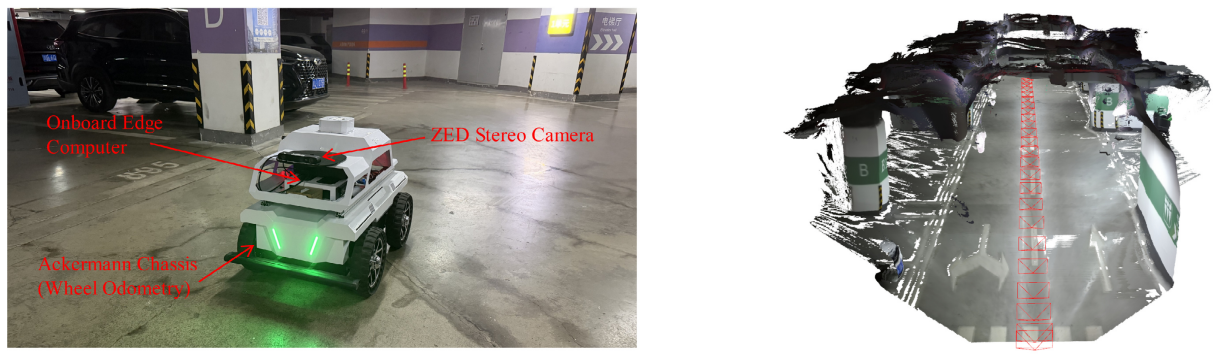}
\caption{Qualitative real-robot execution. Red frustums show the robot trajectory, and the reconstructed mesh is used by the downstream navigation stack.}
\label{fig:supp_real_world_deployment}
\end{figure}

\subsection{Full-Site StructRecon Deployment}
\label{sec:supp_full_site_deployment}

\begin{figure*}[t]
\centering
\includegraphics[width=0.98\textwidth]{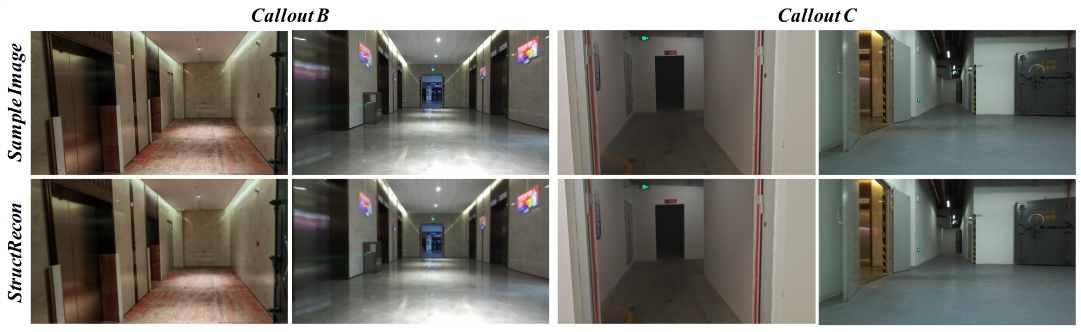}
\caption{\rev{Representative qualitative continuity in ICPARK-StructRecon-Full transition segments. Columns are grouped by callouts B and C of the ICPARK-StructRecon-Full acquisition map, with two representative viewpoints in each group. Rows pair observed RGB frames with StructRecon map renderings at the same camera poses. These examples illustrate local rendering continuity during the uninterrupted complete-route run; they are not a balanced region-wise benchmark, a cross-method comparison, or evidence of cross-region generalization.}}
\label{fig:supp_full_transition_qualitative}
\end{figure*}

StructRecon runs on the complete ICPARK-StructRecon-Full trajectory ($68{,}000\,\mathrm{m}^2$, 137,724 frames, $2.70$ km), including the facility transitions described above. Representative observed and same-pose rendered views from callouts B and C are shown in Fig.~\ref{fig:supp_full_transition_qualitative}. This tests uninterrupted deployment, not equal region-wise reconstruction accuracy. Peak GPU memory is 5GB, matching the $10{,}000\,\mathrm{m}^2$ benchmark despite a $6.8\times$ area increase. The active-block GPU working set follows the camera frustum, whereas offline/CPU storage grows with scene extent. We therefore claim bounded edge-GPU memory, not asymptotic $\mathcal{O}(1)$ scaling or constant memory under arbitrarily dense revisiting. Cross-method ranking uses ICPARK-StructRecon-Benchmark only.

\rev{Tab.~\ref{tab:supp_mem_scaling} makes the working-set/extent separation explicit. As mapped area grows $13.6\times$ (from $5{,}000$ to $68{,}000\,m^2$), peak GPU memory changes only from $4.8$ to $5.0$GB and throughput from $15.1$ to $14.5$FPS, while the active-block count grows from 118 to 140. In contrast, offline/CPU storage grows from $0.7$ to $8.7$GB ($12.4\times$; $R^2{=}0.998$ with area). Thus the scarce GPU budget and streaming latency remain bounded while scene extent is absorbed by host/offline storage. This is a bounded-working-set result, not asymptotic $\mathcal{O}(1)$ memory under arbitrary revisiting.}

\begin{table}[t]
\centering
\small
\setlength{\tabcolsep}{2.5pt}
\renewcommand{\arraystretch}{1.08}
\rev{
\begin{tabular*}{\columnwidth}{@{\extracolsep{\fill}}rrrrr}
\toprule
Area ($m^2$) & Blocks & GPU (GB) & CPU (GB) & FPS \\
\midrule
5{,}000  & 118 & 4.8 & 0.7 & 15.1 \\
15{,}000 & 126 & 4.9 & 1.9 & 14.9 \\
30{,}000 & 132 & 5.0 & 3.8 & 14.7 \\
45{,}000 & 136 & 5.0 & 5.9 & 14.6 \\
68{,}000 & 140 & 5.0 & 8.7 & 14.5 \\
\bottomrule
\end{tabular*}}
\caption{\rev{Memory and throughput vs.\ scene extent for StructRecon. Peak GPU memory and FPS stay bounded as area grows $13.6\times$; active-block count tracks the frustum working set, while offline/CPU block storage grows with extent.}}
\label{tab:supp_mem_scaling}
\end{table}

\subsection{Held-Out In-Domain Cross-Facility Transfer}
\label{sec:supp_cross_site}

\begin{figure*}[t]
\centering
\includegraphics[width=0.79\textwidth]{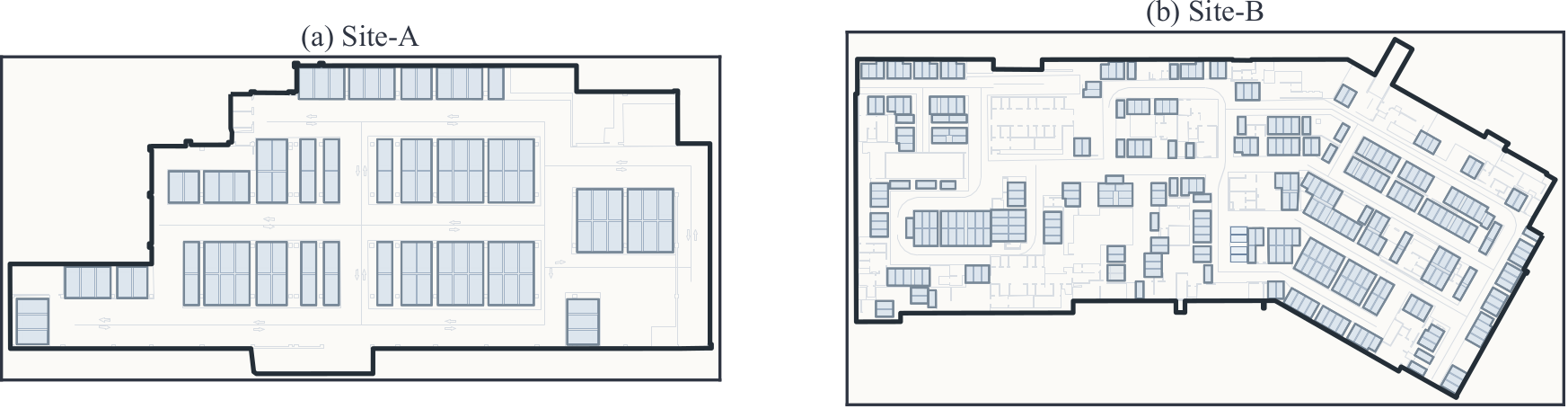}
\caption{\rev{CAD/OSM-derived structural priors for the two held-out facilities, Site-A and Site-B. Dark outlines denote site envelopes, blue rectangles parking assets, blue-gray blocks structural areas, and light lines minor map assets.}}
\label{fig:supp_cross_site_priors}
\end{figure*}
\begin{table}[t]
\centering
\small
\setlength{\tabcolsep}{2.5pt}
\renewcommand{\arraystretch}{1.08}
\rev{
\begin{tabular*}{\columnwidth}{@{\extracolsep{\fill}}lrrrr}
\toprule
Site & Spaces & Area & Frames & Path \\
\midrule
Site-A & 115 & 5{,}600 & 4{,}800 & 165 \\
Site-B & 263 & 12{,}800 & 10{,}500 & 360 \\
\bottomrule
\end{tabular*}}
\caption{\rev{Held-out cross-site statistics. Area is in $m^2$ and path length is in meters. Both sites use CAD/OSM priors and offline LiDAR-map references; lateral/forward ratios are 6.0\% and 5.0\%, and dynamic ratios are 18\% and 15\% for Site-A and Site-B, respectively.}}
\label{tab:supp_cross_site_stats}
\end{table}

\rev{We evaluate frozen-parameter in-domain transfer on two held-out underground-parking facilities, Site-A and Site-B. Both sequences instantiate the ICPARK-StructRecon-Benchmark target regime, testing layout transfer rather than the less frequent ICPARK-StructRecon-Full transitions as separate domains. Each site provides RGB-D, wheel odometry, structural priors (Fig.~\ref{fig:supp_cross_site_priors}), and manually verified offline-LiDAR references. UBA thresholds, loss weights, block size, decoder, PGIS sampling, and scheduling remain frozen from ICPARK-StructRecon-Benchmark. Baselines use the same available inputs and structural prior.}

\rev{Both layouts show the same condition-dependent Fixed-best pattern: versus ParkingTwin, it improves S0.5/combined stress but is less accurate on clean/D-H conditions. This is consistent with the limitation of a globally fixed prior-data balance, while StructRecon is best in all eight settings. The result supports frozen adaptive-arbitration transfer within the target regime, not cross-region or arbitrary-facility generalization.}

\paragraph{UBA sensitivity and arbitration diagnostics.}
Tab.~\ref{tab:supp_uba} shows stable behavior around $\tau_{occ}{=}0.15$, $\tau_{conf}{=}0.05$, and $\gamma_{prior}{=}10$. These values are selected on development and frozen for every test, stress, and held-out-site result. Table~\ref{tab:supp_persistence_sweep} gives the separate post-hoc sweeps for persistence. The controlled arbitration analysis below separately tests directionality, hard versus soft switching, repeated-run stability, and the remaining routing ambiguity.

\begin{table}[t]
\centering
\small
\setlength{\tabcolsep}{1.2pt}
\renewcommand{\arraystretch}{1.08}
\rev{
\begin{tabular*}{\columnwidth}{@{\extracolsep{\fill}}llrrrrrrr}
\toprule
Site & Method & ATE & Acc. & Comp. & C.D. & F & FPS & Mem. \\
\midrule
\multirow{3}{*}{\shortstack{ICPARK-\\StructRecon}}
& ParkingTwin & 8.5 & 5.1 & 5.0 & 5.0 & 0.81 & \textbf{30.0} & 6.0 \\
& Fixed-best & 10.5 & 4.6 & 4.8 & 4.7 & 0.86 & 15.2 & \textbf{5.0} \\
& StructRecon & \textbf{3.5} & \textbf{3.5} & \textbf{4.1} & \textbf{3.8} & \textbf{0.92} & 14.5 & \textbf{5.0} \\
\midrule
\multirow{2}{*}{Site-A}
& ParkingTwin & 9.8 & 5.3 & 5.4 & 5.4 & 0.82 & \textbf{30.1} & 5.8 \\
& StructRecon & \textbf{4.8} & \textbf{3.9} & \textbf{4.5} & \textbf{4.2} & \textbf{0.91} & 14.7 & \textbf{5.0} \\
\midrule
\multirow{2}{*}{Site-B}
& ParkingTwin & 11.9 & 5.6 & 5.9 & 5.8 & 0.80 & \textbf{29.8} & 5.9 \\
& StructRecon & \textbf{5.7} & \textbf{4.2} & \textbf{4.9} & \textbf{4.6} & \textbf{0.90} & 14.5 & \textbf{5.1} \\
\bottomrule
\end{tabular*}}
\caption{\rev{Frozen-parameter in-domain cross-facility results. StructRecon uses the ICPARK-StructRecon-tuned configuration without site-specific threshold, loss-weight, block, or sampling tuning. ATE, Acc., Comp., and C.D. are in centimeters; Mem. is peak GPU memory in GB.}}
\label{tab:supp_cross_site_results}
\end{table}

\begin{table}[t]
\centering
\small
\setlength{\tabcolsep}{2.5pt}
\renewcommand{\arraystretch}{1.08}
\rev{
\begin{tabular*}{\columnwidth}{@{\extracolsep{\fill}}llrrrr}
\toprule
Site & Method & Clean & S0.5 & D-H & S0.5+D-H \\
\midrule
Site-A & ParkingTwin & 9.8 & 24.6 & 14.2 & 31.8 \\
Site-A & Fixed-best & 12.1 & 16.7 & 16.1 & 26.5 \\
Site-A & StructRecon & \textbf{4.8} & \textbf{8.4} & \textbf{6.7} & \textbf{10.8} \\
\midrule
Site-B & ParkingTwin & 11.9 & 28.9 & 16.1 & 36.4 \\
Site-B & Fixed-best & 14.7 & 19.7 & 18.3 & 31.1 \\
Site-B & StructRecon & \textbf{5.7} & \textbf{9.8} & \textbf{7.6} & \textbf{12.7} \\
\bottomrule
\end{tabular*}}
\caption{\rev{Frozen cross-site robustness (ATE RMSE, cm). Fixed-best uses the development-selected $0.10\times$ nominal prior weight, and StructRecon uses its frozen development configuration; neither is site-tuned. S0.5 shifts only the prior; D-H has $>$25\% dynamic ratio; S0.5+D-H applies both.}}
\label{tab:supp_cross_site_robustness}
\end{table}

\begin{table}[t]
\centering
\small
\setlength{\tabcolsep}{2.5pt}
\renewcommand{\arraystretch}{1.08}
\rev{
\begin{tabular*}{\columnwidth}{@{\extracolsep{\fill}}llrr}
\toprule
Setting & Value & ATE (cm) & F-score \\
\midrule
$\tau_{occ}$ & 0.05 & 4.4 & 0.89 \\
$\tau_{occ}$ & 0.10 & 3.6 & 0.91 \\
$\tau_{occ}$ & \textbf{0.15} & \textbf{3.5} & \textbf{0.92} \\
$\tau_{occ}$ & 0.20 & 3.7 & 0.91 \\
$\tau_{occ}$ & 0.30 & 4.5 & 0.89 \\
\midrule
$\tau_{conf}$ & 0.03 & 4.1 & 0.90 \\
$\tau_{conf}$ & \textbf{0.05} & \textbf{3.5} & \textbf{0.92} \\
$\tau_{conf}$ & 0.08 & 3.7 & 0.91 \\
$\tau_{conf}$ & 0.12 & 4.2 & 0.89 \\
\midrule
$\gamma_{prior}$ & 5  & 5.0 & 0.89 \\
$\gamma_{prior}$ & 8  & 3.8 & 0.91 \\
$\gamma_{prior}$ & \textbf{10} & \textbf{3.5} & \textbf{0.92} \\
$\gamma_{prior}$ & 15 & 3.7 & 0.91 \\
$\gamma_{prior}$ & 20 & 4.3 & 0.90 \\
\bottomrule
\end{tabular*}}
\caption{\rev{UBA threshold sensitivity on the development protocol. Defaults are bold and frozen for all reported evaluation conditions.}}
\label{tab:supp_uba}
\end{table}

\begin{table}[t]
\centering
\small
\begin{tabular}{cc@{\qquad}cc}
\toprule
$\rho$ & ATE (cm) & $\tau_{\mathrm{pers}}$ & ATE (cm) \\
\midrule
0.90 & 10.6 & 0.35 & 11.3 \\
0.93 & 10.1 & 0.45 & 10.1 \\
\textbf{0.95} & \textbf{9.8} & \textbf{0.50} & \textbf{9.8} \\
0.97 & 10.3 & 0.55 & 10.2 \\
0.98 & 11.0 & 0.65 & 11.6 \\
\bottomrule
\end{tabular}
\caption{Post-hoc persistence sensitivity under Combined. Each pair of columns varies one parameter with all others fixed at their development values. Bold marks the previously selected defaults.}
\label{tab:supp_persistence_sweep}
\end{table}

\subsection{Controlled Arbitration Analysis}
\label{sec:supp_controlled_arbitration}

All variants retain the StructRecon representation, PGIS, initialization, pose refinement, optimization schedule, ray budget, and loss coefficients; only the arbitration rule changes. Fixed-best uses the development-selected $0.10\lambda_0$. Residual-only replaces directional routing with residual-magnitude weighting. Prior-only fixes $w_{\mathrm{data}}=1$; Data-only fixes $w_{\mathrm{prior}}=1$. Soft UBA retains the same $c_{\mathrm{near}}$ test and EMA but smooths only the final gate. UBA w/o persistence sets $c_{\mathrm{occ}}=c_{\mathrm{near}}$ and otherwise matches UBA. Combined applies S0.5 and D-H in one sequence, without requiring the two corruptions on the same ray. SR-Stale moves a selected prior wall surface $0.5$\,m behind a valid nearer static surface while keeping RGB-D, odometry, and references fixed, preserving the same-cell geometric ambiguity.

\begin{table}[t]
\centering
\small
\setlength{\tabcolsep}{1.4pt}
\renewcommand{\arraystretch}{1.06}
\begin{tabular*}{\columnwidth}{@{\extracolsep{\fill}}lrrrrr}
\toprule
Variant & Clean & S0.5 & D-H & Comb. & SR-Stale \\
\midrule
Fixed-best & 10.5 & 15.5 & 16.0 & 24.0 & 29.0 \\
Residual-only & 9.6 & 18.2 & 14.8 & 24.6 & 12.4 \\
Prior-only & 5.7 & 8.9 & 22.7 & 26.8 & \textbf{7.1} \\
Data-only & 31.8 & 69.5 & 13.2 & 73.8 & 58.4 \\
Soft UBA & 7.6 & 12.1 & 9.4 & 16.3 & 18.1 \\
UBA w/o pers. & 4.5 & 10.2 & 6.3 & 12.0 & 22.8 \\
\textbf{UBA} & \textbf{3.5} & \textbf{7.4} & \textbf{5.6} & \textbf{9.8} & 17.2 \\
\bottomrule
\end{tabular*}
\caption{Controlled arbitration results (ATE RMSE, cm). UBA w/o persistence changes only that gate. Its full-condition row and all SR-Stale entries are standardized diagnostics; other Clean--Combined values are three-run means except Data-only.}
\label{tab:supp_controlled_arbitration}
\end{table}

\begin{table}[t]
\centering
\small
\setlength{\tabcolsep}{2.0pt}
\renewcommand{\arraystretch}{1.06}
\begin{tabular*}{\columnwidth}{@{\extracolsep{\fill}}lrrrr}
\toprule
Variant & Clean & S0.5 & D-H & Combined \\
\midrule
Fixed-best & $10.5{\pm}0.8$ & $15.5{\pm}1.1$ & $16.0{\pm}1.0$ & $24.0{\pm}1.5$ \\
Residual-only & $9.6{\pm}0.6$ & $18.2{\pm}1.1$ & $14.8{\pm}0.9$ & $24.6{\pm}1.4$ \\
Prior-only & $5.7{\pm}0.4$ & $8.9{\pm}0.6$ & $22.7{\pm}1.4$ & $26.8{\pm}1.7$ \\
\textbf{UBA} & $\mathbf{3.5{\pm}0.3}$ & $\mathbf{7.4{\pm}0.5}$ & $\mathbf{5.6{\pm}0.4}$ & $\mathbf{9.8{\pm}0.7}$ \\
\bottomrule
\end{tabular*}
\caption{Three-run mean$\pm$standard deviation (ATE RMSE, cm) for the key controlled variants.}
\label{tab:supp_arbitration_repeats}
\end{table}

\paragraph{Conflict-ray routing.}
We define $\mathcal{R}_{\mathrm{conf}}=\{r:e_D(r)>\tau_{occ}\}$. A conflict ray routes to data suppression when $c_{\mathrm{occ}}(r)=1$ and to prior suppression otherwise; hence the conditional rates sum to $100\%$. The statistic is diagnostic only and does not alter optimization.

\begin{table}[t]
\centering
\small
\begin{tabular*}{\columnwidth}{@{\extracolsep{\fill}}lrr}
\toprule
Condition & Prior supp. & Data supp. \\
\midrule
Clean & 66.7\% & 33.3\% \\
S0.5 & 90.0\% & 10.0\% \\
D-H & 15.1\% & 84.9\% \\
SR-Stale w/o pers. & 10.3\% & 89.7\% \\
SR-Stale (UBA) & 26.1\% & 73.9\% \\
\bottomrule
\end{tabular*}
\caption{Suppression routes conditioned on conflict rays. S0.5 and D-H show the intended specialization; the SR-Stale pair isolates world-space persistence.}
\label{tab:supp_branch_activation}
\end{table}

\begin{table}[t]
\centering
\small
\setlength{\tabcolsep}{1.8pt}
\begin{tabular*}{\columnwidth}{@{\extracolsep{\fill}}lrrrrr}
\toprule
SR-Stale & Fixed & Resid. & Prior & Data & UBA \\
\midrule
0.25\,m & 18.5 & 8.9 & \textbf{5.8} & 38.0 & 10.8 \\
0.50\,m & 29.0 & 12.4 & \textbf{7.1} & 58.4 & 17.2 \\
1.00\,m & 46.0 & 20.5 & \textbf{11.0} & 79.0 & 28.0 \\
\bottomrule
\end{tabular*}
\caption{SR-Stale strength sweep (ATE RMSE, cm). As the ambiguous stale-prior offset grows, UBA increasingly suppresses valid nearer static evidence and trails Prior-only.}
\label{tab:supp_sr_stale}
\end{table}

\begin{table}[t]
\centering
\small
\begin{tabular*}{\columnwidth}{@{\extracolsep{\fill}}lr}
\toprule
Method under $3^\circ$ prior yaw & ATE (cm) \\
\midrule
ParkingTwin & 25.5 \\
Fixed-best & 18.7 \\
Residual-only & 15.2 \\
Prior-only & 9.1 \\
\textbf{UBA} & \textbf{8.0} \\
\bottomrule
\end{tabular*}
\caption{Rotational prior-misregistration stress. RGB-D, odometry, references, and frozen parameters remain unchanged.}
\label{tab:supp_yaw_stress}
\end{table}

% ---------------------------------------------------------
\subsection{Ambiguous Conflicts Across Twelve Routes}
\label{sec:supp_route_audit}
Across 12 held-out routes, independent reference review assigned each of 3,600 distinct conflict episodes to one of three groups. The counts were 288 ambiguity-like, 3,132 other, and 180 unverifiable. Ambiguity-like episodes had geometry consistent with a stale prior or persistent foreground at the same patch. The 288 identified episodes account for 8.0\% of the sample. If all 180 unverifiable episodes were also ambiguity-like, the share would reach $468/3{,}600=13.0\%$. These bounds apply to the sampled conflicts.

Of the 288 ambiguity-like episodes, 250 had at least 20 subsequent valid observations of the same physical patch. We scored the routing decision at the twentieth observation against the reference assessment. An error suppressed valid depth under a stale prior or relaxed a valid prior under foreground interference. There were 14 such errors in 250 endpoints (5.6\%). The other 38 episodes ended before the twentieth observation. Across all 288 episodes, treating every censored endpoint as correct or every one as incorrect gives error bounds of 4.9--18.1\%. Both the map and pose estimates evolve during follow-up.

\subsection{Held-Out Warehouse Route}
\label{sec:supp_warehouse}
On one warehouse route with a usable structural prior, StructRecon achieved 12.9\,cm ATE and Fixed-best 27.0\,cm with their development settings frozen. Summing absolute lateral and forward displacements in each pose's local ground-plane frame gave a lateral-to-forward ratio of 24\%, compared with 4.3\% on ICPARK-StructRecon-Full. This route provides a single transfer measurement under greater lateral motion.

\subsection{Paired Moving-Foreground Intervention}
\label{sec:supp_dynamic_intervention}
Each of ten held-out routes supplied a pair of RGB-D sequences with identical background, camera motion, odometry, and structural prior. In one sequence of each pair, we added depth-consistent moving foreground to both color and depth. The added foreground covered 30\% of valid RGB-D pixels on average. Table~\ref{tab:supp_dynamic_intervention} gives ATE for both runs. Real-Dyn groups naturally occurring motion in the recorded sequences.

\begin{table}[t]
\centering
\small
\begin{tabular}{lrr}
\toprule
Method & Before injection & With added foreground \\
\midrule
UBA & 4.1 & 6.0 \\
Cue-aware IRLS & 6.9 & 10.6 \\
Fixed-best & 11.0 & 18.7 \\
\bottomrule
\end{tabular}
\caption{ATE RMSE (cm) on ten paired routes before and after the moving-foreground intervention.}
\label{tab:supp_dynamic_intervention}
\end{table}

\section{Additional Method and Implementation Details}
\label{sec:supp_method_details}

\subsection{SDF-Based Volume Rendering}
For a parameterized ray $r(s) = \mathbf{o} + s \mathbf{d}$, where $\mathbf{o}$ is the camera center, $\mathbf{d}$ is a unit direction vector, and $s \in [s_{\min}, s_{\max}]$, the transmittance $T(s)$ at position $s$ follows the Beer--Lambert law:
\begin{equation}
T(s) = \exp\left(-\int_{s_{\min}}^{s} \sigma(r(u)) \, \mathrm{d}u\right).
\end{equation}
The continuous expected color $\hat{\mathbf{C}}(r)$ and depth $\hat{D}(r)$ are defined as:
\begin{align}
\hat{\mathbf{C}}(r) &= \int_{s_{\min}}^{s_{\max}} T(s)\, \sigma(r(s)) \, \mathbf{c}(r(s)) \, \mathrm{d}s, \\
\hat{D}(r) &= \int_{s_{\min}}^{s_{\max}} T(s)\, \sigma(r(s)) \, s \, \mathrm{d}s.
\end{align}
In the discrete approximation, we partition the interval into ordered samples $\{s_n\}_{n=1}^N$ with step sizes $\Delta_n = s_{n+1}-s_n$, and denote $\sigma_n=\sigma(r(s_n))$. The rendering weight is:
\begin{equation}
w_n = \exp\left(-\sum_{k=1}^{n-1} \sigma_k \Delta_k\right)\left(1 - \exp(-\sigma_n \Delta_n)\right).
\end{equation}
We clip exponential terms and stop integration when the accumulated weight reaches $\tau_{stop}=0.995$.

\subsection{Depth-Guided SDF Supervision and UBA-Reweighted Losses}
For clarity, we denote the observed RGB-D depth on ray $r$ by $D_{\mathrm{obs}}(r)$. For a sampled point $p_n=r(s_n)$, the signed distance to the observed surface along the ray is $d_n = D_{\mathrm{obs}}(r) - s_n$. Because the depth-guided SDF supervision is derived from the same observed depth as the data term, it is reweighted by the same data weight $w_{\mathrm{data}}(r)$ (defined below), so that a near-depth-corrupted ray cannot supervise the SDF through a side channel. The depth-guided truncated SDF loss is:
\begin{align}
\mathcal{L}_{center} &=
\frac{1}{|\mathcal{R}|} \sum_{r \in \mathcal{R}} w_{\mathrm{data}}(r) \sum_{n=1}^{N} \notag\\
&\quad \rho_{\delta}\!\left(\phi_g(p_n) - d_n\right)
\mathbb{I}\!\left(|d_n| \le \tau\right), \\
\mathcal{L}_{fs} &=
\frac{1}{|\mathcal{R}|} \sum_{r \in \mathcal{R}} w_{\mathrm{data}}(r) \sum_{n=1}^{N} \notag\\
&\quad \rho_{\delta}\!\left(\phi_g(p_n) - \tau\right)
\mathbb{I}\!\left(d_n > \tau\right).
\end{align}
The Eikonal regularizer does not depend on observed depth and is therefore left unweighted:
\begin{equation}
\mathcal{L}_{eikonal} = \mathbb{E}_{p \sim \mathcal{P}} \left[ \left( \|\nabla \phi_g(p)\|_2 - 1 \right)^2 \right],
\end{equation}
and the weighted SDF loss is:
\begin{equation}
\mathcal{L}_{sdf} = w_{center}\mathcal{L}_{center} + w_{fs}\mathcal{L}_{fs} + w_{eikonal}\mathcal{L}_{eikonal}.
\end{equation}

\noindent\textbf{Data-consistency losses and UBA.}
UBA uses the rendered-observed depth residual
\begin{equation}
e_D(r) = |\hat{D}(r) - D_{\mathrm{obs}}(r)|,
\end{equation}
and the unnormalized depth-dispersion proxy $\hat{\sigma}_D(r)$ from the UBA formulation in the main paper. For ray $r_t$, we define the confident near-depth contradiction indicator
\begin{equation}
\begin{aligned}
c_{\mathrm{near}}(r_t)=\mathbb{I}\!\big[
&D_{\mathrm{obs}}(r_t)<\hat D(r_t)-\tau_{occ}\\
&{}\land\hat\sigma_D(r_t)<\tau_{conf}\big].
\end{aligned}
\end{equation}
The observed point $\mathbf{x}_t=T_t\pi^{-1}(r_t,D_{\mathrm{obs}}(r_t))$ is assigned to world-space cell $v(\mathbf{x}_t)$. To update each cell at most once per frame, we aggregate its sampled-ray indicators as
\begin{equation}
\bar c_{\mathrm{near},t}(v)=
\max_{r_t:\,v(\mathbf{x}_t)=v}c_{\mathrm{near}}(r_t).
\end{equation}
Each addressed cell then receives one EMA update,
\begin{equation}
p_t(v)=\rho p_{t-1}(v)+(1-\rho)\bar c_{\mathrm{near},t}(v),
\end{equation}
while an unaddressed cell retains $p_t(v)=p_{t-1}(v)$. Starting from zero, $k$ successive positive updates to the same cell give $p_k=1-\rho^k$. For $\rho=0.95$ and $\tau_{\mathrm{pers}}=0.50$, the first crossing is at $k=14$. Frames in which the cell is unvisited contribute no updates. The observation-suppression gate is
\begin{equation}
c_{\mathrm{occ}}(r_t)=c_{\mathrm{near}}(r_t)
\mathbb{I}\!\left[p_t(v(\mathbf{x}_t))<\tau_{\mathrm{pers}}\right].
\end{equation}
We use this gate for both weights so that the data-truncation and prior-decay branches are mutually exclusive:
\begin{align}
w_{\mathrm{data}}(r) &=
\begin{cases}
\epsilon_{\mathrm{data}}, & c_{\mathrm{occ}}(r)=1,\\
1, & \text{otherwise},
\end{cases}\\
w_{\mathrm{prior}}(r) &=
\begin{cases}
1, & c_{\mathrm{occ}}(r)=1,\\
\exp(-\gamma_{\mathrm{prior}} e_D(r)), & \text{otherwise}.
\end{cases}
\end{align}
The same data weight $w_{\mathrm{data}}(r)$ is applied to all depth-derived supervision on ray $r$, including the depth-guided truncated SDF terms $\mathcal{L}_{center}$ and $\mathcal{L}_{fs}$ defined above, so that a near-depth-corrupted ray cannot influence the SDF through a side channel. Color and Eikonal terms are unaffected. The resulting losses are:
\begin{align}
\mathcal{L}_{depth}^{dual} &=
\frac{1}{|\mathcal{R}_D|} \sum_{r \in \mathcal{R}_D} \notag\\
&\quad w_{\mathrm{data}}(r)\rho_{\delta}\!\left(\hat{D}(r) - D_{\mathrm{obs}}(r)\right), \\
\mathcal{L}_{prior}^{dual} &=
\frac{1}{|\mathcal{R}_D|} \sum_{r \in \mathcal{R}_D}\sum_{p_n \in r} \notag\\
&\quad w_{\mathrm{prior}}(r)m(p_n)
\rho_{\delta}\!\left(\phi_g(p_n) - \tilde{\phi}_{prior}(p_n)\right), \\
\mathcal{L}_{color} &=
\frac{1}{|\mathcal{R}_C|} \sum_{r \in \mathcal{R}_C} \notag\\
&\quad \|\hat{\mathbf{C}}(r) - \mathbf{C}_{\mathrm{obs}}(r)\|_2^2.
\end{align}

\paragraph{Normalized depth moments.}
Let $A=\sum_n w_n$, $q_n=w_n/\max(A,10^{-8})$, and $\mu=\sum_n q_n s_n$. In this diagnostic the dispersion is
\[
  \sigma_{\rm norm}=\sqrt{\textstyle\sum_n q_n(s_n-\mu)^2+10^{-6}}.
\]
The near-depth ordering test still uses the original rendered depth. At $A<0.9$ the confidence gate is closed, so $w_{\rm data}=1$ and the prior follows its residual-dependent branch. Under Combined, ATE and static F-score at 5\,cm were 10.0\,cm and 0.78, compared with 9.8\,cm and 0.79 for the main UBA rule.

\paragraph{Color-weighted supervision.}
A separate variant multiplies each valid hit ray's squared RGB residual by $w_{\rm data}$ before averaging over the same color rays, for current frames and replayed keyframes. Only the color loss changes. It yielded 9.5\,cm ATE and 0.80 static F-score at 5\,cm under Combined. In the main model color residuals retain their gradients through geometry and pose.

\paragraph{Structural limitation of residual-only weighting.}
The following observation makes precise why magnitude-only weighting cannot realize both UBA responses. Let $(w_{\mathrm{prior}}(e),w_{\mathrm{data}}(e))$ depend only on $e=|\hat D-D_{\mathrm{obs}}|$. Two equal-magnitude residuals may nevertheless require opposite actions: relaxing a biased prior while keeping a valid observation, or suppressing a foreground-like observation while retaining the prior-supported static surface. A residual-only rule receives identical input and must return identical weights. UBA breaks this magnitude symmetry with depth ordering, rendering confidence, and lightweight world-space persistence, enabling different directional responses. The no-persistence control shows that repeated evidence reduces misrouting, but the full SR-Stale result shows that these cues do not create causal identifiability.

\paragraph{Soft UBA.}
Soft UBA retains the same hard $c_{\mathrm{near}}(r_t)$ test, cell association, and EMA update as UBA. It changes only the final persistence routing gate; all losses, features, pose refinement, sampling, and schedules remain identical. With sigmoid $\sigma(\cdot)$,
\begin{align}
g_{\mathrm{soft}}(r_t)={}&c_{\mathrm{near}}(r_t)
\sigma\!\left(
\frac{\tau_{\mathrm{pers}}-p_t(v(\mathbf{x}_t))}
{T_{\mathrm{pers}}}
\right),\\
w_{\mathrm{data}}^{soft}(r_t)={}&1-(1-\epsilon_{data})g_{\mathrm{soft}}(r_t),\\
w_{\mathrm{prior}}^{soft}(r_t)={}&g_{\mathrm{soft}}(r_t)
+(1-g_{\mathrm{soft}}(r_t))e^{-\gamma_{prior}e_D(r_t)}.
\end{align}
We fix $T_{\mathrm{pers}}=0.05$ across Clean, S0.5, D-H, Combined, and SR-Stale. Soft UBA therefore isolates hard versus soft final routing. Its gap to hard UBA, especially 16.3 versus 9.8\,cm under Combined, shows that the mutually exclusive hard switch contributes in addition to bidirectionality.

\subsection{Architecture and Implementation Details}
\label{sec:supp_impl}

\textbf{Why a deterministic gate rather than a learned one.}
We intentionally implement the arbitration cue as a deterministic lightweight gate rather than a learned conflict classifier. The target setting requires online operation on a 6GB edge GPU, no per-site retraining, no dynamic-object labels as method input, and predictable behavior under navigation, favoring a fixed-parameter rule with bounded overhead. This is a deployment-driven choice, not a claim that arbitration cannot be learned. Residual-only, single-branch, and Soft-UBA controls test the directional and switching structure without fitting a site-specific classifier. A learned or semantic cue is a natural extension, particularly for the SR-Stale ambiguity.

\textbf{Block-wise dual-scale tri-planes.}
The scene is partitioned into active blocks of $8\,\text{m}\times8\,\text{m}$ physical size on the XY plane. Blocks intersected by sampled frustum rays reside on the GPU. When blocks become inactive, least-recently-used eviction transfers them to CPU memory. Each block contains coarse- and fine-scale tri-plane features: the coarse scale covers large free-space regions, while the fine scale captures high-frequency surface details. The channel dimension of each feature plane is set to $C=32$.

\begin{figure}[t]
\centering
\begin{tabular}{@{}c@{\hspace{8pt}}c@{}}
\includegraphics[width=0.225\textwidth]{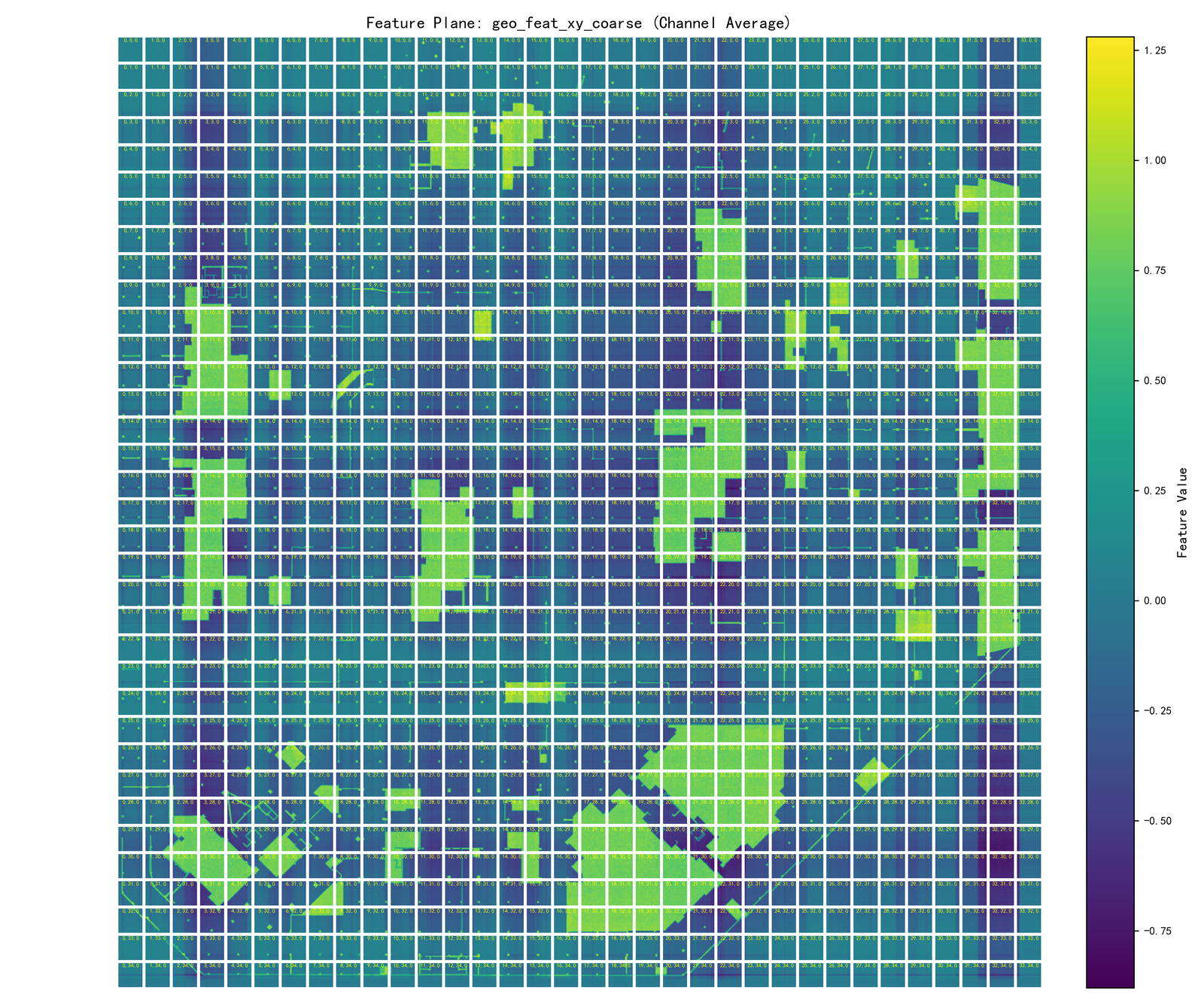} &
\includegraphics[width=0.225\textwidth]{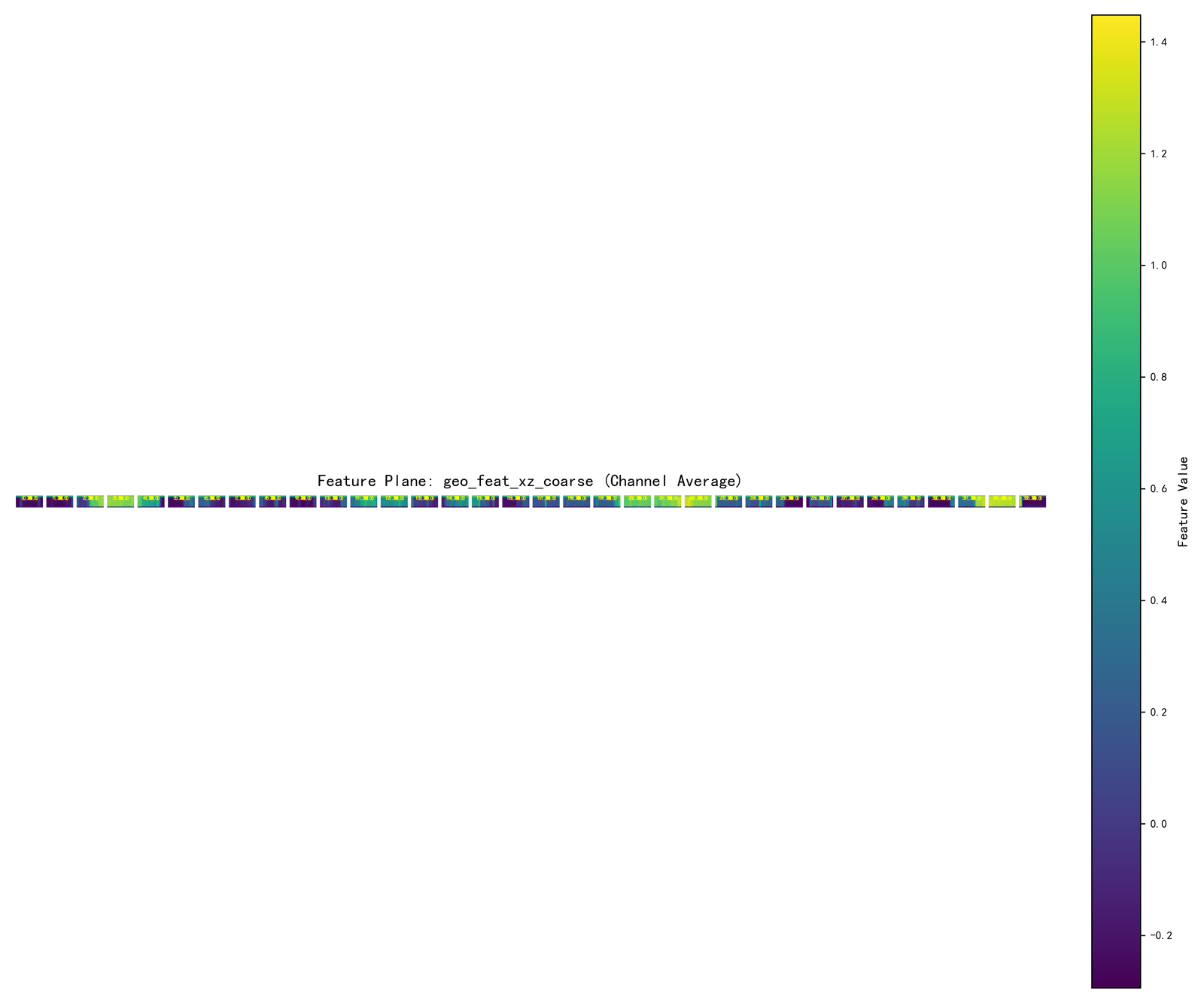} \\
(a) XY plane & (b) XZ (vertical) plane
\end{tabular}
\caption{Coarse tri-plane features after prior-initialized decoding and per-block averaging over channels. Each $8\,\text{m}\times8\,\text{m}$ block boundary is visible, and the prior footprint is preserved. (a) XY plane; (b) XZ plane, where the vertical axis corresponds to elevation.}
\label{fig:supp_feat_planes}
\end{figure}

\textbf{Decoder architecture.}
Bilinearly sampled geometry/appearance features are fed into shallow MLP decoders. The geometry decoder has two hidden layers (64 neurons each) with Softplus activations and outputs the SDF value $\phi_g(p)$. The appearance decoder has three hidden layers (64 neurons each), additionally takes the view direction $\mathbf{d}$ and the geometric normal as input, and outputs RGB color $\mathbf{c}(p)$.

\textbf{Joint optimization of poses and scene.}
Let $B_t$ be the body-to-world wheel pose, $E$ the camera-to-body transform, and $T_t$ the camera-to-world estimate. Wheel odometry initializes each new pose as $T_{t-1}O_t$, with
\begin{align*}
\Delta B_t &= B_{t-1}^{-1}B_t, & O_t &= E^{-1}\Delta B_t E,\\
e_t &= \log\!\left[O_t^{-1}(T_{t-1}^{-1}T_t)\right]^\vee .
\end{align*}
For $M$ poses including the window boundary, the translation-first residual gives
\begin{align*}
\mathcal L_{\rm odom} &= \frac{1}{M-1}\sum_{t=2}^M e_t^\top W e_t,\\
 W&=\operatorname{diag}(10,10,1,1,1,1).
\end{align*}
The loss coefficient is $\lambda_{\rm odom}=10$. Four refinement steps per frame update the map and at most eight recent poses. Each pose update left-multiplies $T$ by $\exp(\delta\xi^\wedge)$. The window boundary and the global first pose remain fixed.

\paragraph{Fixed-pose voxel-hash TSDF.}
With fixed reference poses and identical inputs, we accumulated prior and observed distances separately in a voxel-hash TSDF. Each variant rendered its own field with the same renderer and arbitration cues. Replacing development-tuned fixed fusion with UBA raised the Combined F-score at 5\,cm from 0.70 to 0.78. Fixing poses isolates the effect of the fusion rule.

\subsection{Hyperparameters and Scheduling}
\label{sec:supp_hyperparams}

\textbf{PGIS sampling parameters.}
The total number of samples per ray is $N = N_s + N_p$, with $N_s:N_p=1:1$. For the sampling distribution, we use $\tau_s = 1.5$ and $\epsilon = 2\times10^{-3}$. To prevent excessive clustering, we enforce a minimum spacing of $\Delta_{\min}=0.25$ voxels.

\textbf{Loss weights and warm-up scheduling.}
We use base weights $\lambda_{visual}=1.0$ (depth 1.0, color 0.1), $\lambda_{sdf}=1.0$, $\lambda_{odom}=10.0$, and $\lambda_{prior}^{max}=1.0$. During the first $T_{warm}=500$ steps, we linearly ramp up the prior weight and UBA decay factor:
\begin{align}
\lambda_{\mathrm{prior}}(t) &= \lambda_{\mathrm{prior}}^{max} \cdot \min\left(1, \frac{t}{T_{warm}}\right), \\
\gamma(t) &= \gamma_0 \cdot \min\left(1, \frac{t}{T_{warm}}\right), \quad \gamma_0 = 10.0.
\end{align}
The warm-up prevents early over-commitment to prior weighting and residual-dependent decay.

\textbf{UBA thresholds.}
$\tau_{occ}=0.15\,\text{m}$, $\tau_{conf}=0.05\,\text{m}$, $\epsilon_{data}=0.01$, $\gamma_{prior}=10.0$, $\rho=0.95$, and $\tau_{\mathrm{pers}}=0.50$.

\textbf{Persistence implementation.}
The world-space cell size is $0.25\,\text{m}\times0.25\,\text{m}\times0.25\,\text{m}$, and every EMA state is initialized as $p_0(v)=0$. Sampled rays addressing the same cell are reduced to one binary cell-level event, so each cell is updated at most once per frame.

\textbf{Soft-UBA temperature.}
$T_{\mathrm{pers}}=0.05$. This value is fixed across every controlled condition.

% ---------------------------------------------------------
\section{Additional Qualitative Results and Operating Boundaries}
\label{sec:supp_qualitative_boundaries}

\noindent\textbf{Operating boundaries.}
StructRecon requires structural-prior support or sufficient RGB-D observations. It does not hallucinate unobserved overhead structure, cannot correct severely missing structure without observation support, and remains bounded by the configured active-block budget. More fundamentally, depth ordering, rendering confidence, and lightweight world-space persistence are not causal identifiers: a stale prior and valid nearer static observations can remain indistinguishable from foreground interference under the available geometric cues. SR-Stale quantitatively exposes this prior-trusting failure.

\noindent\textbf{Empirical scope.}
Controlled comparisons use ICPARK-StructRecon-Benchmark in the aisle-dominated target regime, while Site-A/B test frozen transfer across layouts in that regime. ICPARK-StructRecon-Full retains facility transitions for aggregate deployment and scalability, not balanced region-wise generalization. Although arbitration is not tied to a parking-specific primitive, transfer to different regions or facility classes remains future work.